\PassOptionsToClass{acmthm=false}{acmart}
\documentclass[manuscript,nonacm,screen]{acmart}
\usepackage{arxiv-affiliations}
\graphicspath{{arxiv/}}
\makeatletter
\ifPDFTeX
  \IfFormatAtLeastTF{2025-06-01}{%
    \IfPackageAtLeastTF{microtype}{2025-07-09}{}{%
      \patchcmd{\MT@setup@expansion}{\color@begingroup\everypar}
        {\color@begingroup\tracinglostchars\z@\everypar}{}{}%
      \patchcmd{\MT@setup@expansion}{\pdfadjustspacing\z@\everypar}
        {\pdfadjustspacing\z@\tracinglostchars\z@\everypar}{}{}%
    }%
  }{}%
\fi
\def\@mktitle{\@mktitle@iii}
\def\@mkauthors{\begingroup
  \hsize=\textwidth
  \renewcommand\department[2][0]{##2\par}%
  \def\institution##1{\global\@ACM@instpresenttrue##1\par}%
  \def\city##1{\global\@ACM@citypresenttrue\@ACM@addtoaddress{##1}}%
  \def\country##1{\global\@ACM@countrypresenttrue\@ACM@addtoaddress{##1}}%
  \@mkauthors@iii
  \endgroup}
\makeatother

\usepackage{subcaption}

\usepackage{algorithm}
\usepackage{algorithmic}
\newlength{\figw}

\usepackage{multirow}
\usepackage{colortbl}
\usepackage{siunitx}
\DeclareSIUnit\angstrom{\text{Å}}
\usepackage{cleveref}
\Crefname{equation}{Eq.}{Eqs.}

\newcommand{\authorcheck}[1]{{\color{magenta}[Author check: #1]}}

\newtheorem{proposition}{Proposition}
\newtheorem{restatedproposition}{Proposition}
\crefalias{restatedproposition}{proposition}
\newtheorem{theorem}{Theorem}[section]
\newtheorem{appendixproposition}[theorem]{Proposition}
\newtheorem{lemma}[theorem]{Lemma}

\newcommand{\Fock}{\mathbf{F}}

\newcommand{\helm}{HELM}
\newcommand{\maloqname}{MALOQ}

\begin{document}
\emergencystretch=3em
\setcounter{dbltopnumber}{3}
\renewcommand{\dbltopfraction}{0.9}
\renewcommand{\dblfloatpagefraction}{0.8}
\renewcommand{\textfraction}{0.08}

\title[Scaling Electronic Structure Prediction via Chemistry-Aware Graph Parallelism]{Scaling Electronic Structure Prediction via Chemistry-Aware Graph Parallelism}

\author{Chanhui Lee}
\email{chanhui-lee@korea.ac.kr}
\affiliation{%
  \institution{Korea University}
  }

\author{Jaedeok Kim}
\authornote{Co-corresponding authors.}
\email{jaedeokk@nvidia.com}
\affiliation{%
  \institution{NVIDIA}
  }

\author{Sungwoong Kim}
\authornotemark[1]
\email{swkim01@korea.ac.kr}
\affiliation{%
  \institution{Korea University}
  }

\author{Sungbin Lim}
\authornotemark[1]
\email{sungbin@korea.ac.kr}
\affiliation{%
  \institution{Korea University}
  }
\affiliation{%
  \institution{National Research Council of Science \& Technology}
  }

\authorsaddresses{}
 
\begin{abstract}
Extending electronic-structure models to broad chemical space and large molecules requires efficient computation and graph parallelism.
We propose Chemistry-aware graph Parallelism (ChemP), which enables chemically effective computation via per-atom degree bounds and balances the resulting heterogeneous computation across GPUs.
We also extend the training data to 1.07\,M molecules up to 350 atoms and spanning 83 elements at the $\omega$B97M-V/def2-TZVPD level of theory.
Based on ChemP and the extended data, we train models to predict the density functional theory (DFT) Fock matrix across parameter sizes from 30.7\,M to 14.5\,B.
On twelve chemical domains, including lanthanides, ChemP reduces the training time of a 14.5\,B-parameter model by \SI{60.1}{\percent}, relative to prior edge-balancing parallelism with uniform degree execution.
The Fock prediction error decreases monotonically as the model scales, and every model has a lower Fock-matrix mean absolute error than the previous state-of-the-art model, \helm{}, on its two released test sets.
Finally, as a DFT self-consistent field initial guess, the Fock matrix predicted by the 14.5\,B model reduces DFT computation wall time by an average \SI{22.0}{\percent} on molecules of up to 350 atoms, and by \SI{22.7}{\percent} on molecules of up to 455 atoms beyond the training scale.
\end{abstract}


\maketitle

\begingroup
\setlength{\textfloatsep}{7pt plus 2pt minus 2pt}
\setstretch{1.18}
\section{Introduction}
\label{sec:intro}
Electronic structure determines the energies, geometries, and reactivity of molecules, which makes it central to chemistry~\citep{becke2014}.
Molecular electronic structure is commonly represented by the Kohn--Sham Fock matrix $\Fock$ or the density matrix.
Computing $\Fock$ with Kohn--Sham density functional theory (DFT)~\citep{hohenberg1964,kohn1965} requires an iterative self-consistent field (SCF) calculation whose cost grows superlinearly with the number of atomic orbital (AO) basis functions~\citep{helgaker2000}, a set of atom-centered functions that describe where electrons are likely to be found.
Electronic-structure models predict $\Fock$ directly from the molecular structure~\citep{qhnet2023,helm2025,qhflow2} through molecular graph SO(2) convolution~\citep{escn2023}.
Modeling chemically diverse molecules requires scaling both electronic-structure models and their training data, as in machine-learned interatomic potentials~\citep{omol25,uma2025}.
However, the computational challenges of training on such diverse datasets remain insufficiently addressed.

The training cost of electronic-structure models depends strongly on the angular degree bound on each edge.
The angular degree bound determines how much detail the model represents for the interatomic electronic structure of the edge.
Correspondingly, the computational cost of SO(2) convolution on each edge of the molecular graph grows cubically with the angular degree bound.
SO(2) convolution accounts for most of the computational cost in eSCN-style equivariant networks~\citep{escn2023,esen2025}.
Recently, \helm{}~\citep{helm2025} scaled electronic-structure prediction to 150-atom training molecules and 58 elements, excluding lanthanides.
Since the angular degree bound varies with per-atom element types of the edge, scaling element coverage requires accounting for the variation in degree bounds across edges.
However, \helm{}~\citep{helm2025} trains with a dataset-wide uniform degree bound.
Extending a uniform degree backbone to lanthanides in def2-TZVPD raises the uniform degree bound from 6 to 8, so every atom pair requires the higher cost.
For example, in a hydrocarbon molecule, the effective degree bound for a carbon-to-hydrogen edge is 4.
However, a degree-8 SO(2) convolution on the carbon-to-hydrogen edge performs about 6.2 times as much computation as a degree-4 SO(2) convolution.
Therefore, we adapt the degree bound to each atom and distribute atoms across GPUs considering the balance of the resulting heterogeneous computation.

\begin{figure}
\captionsetup{skip=4pt}
\centering
\includegraphics[width=\linewidth]{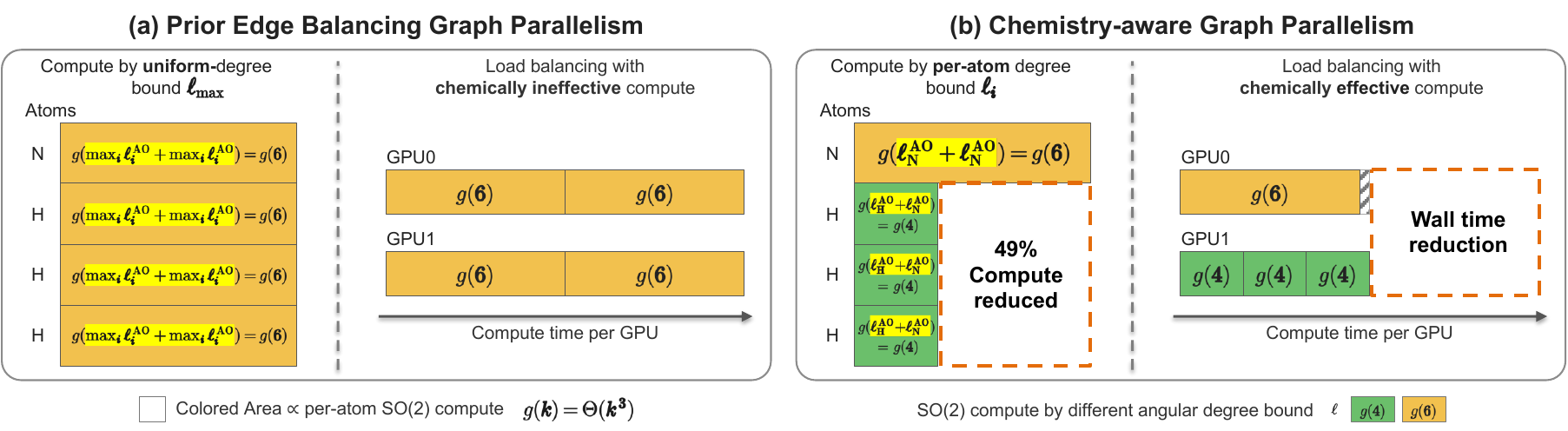}
\caption{Comparison of ChemP and prior edge-balancing parallelism.
(a) Prior edge-balancing parallelism computes every edge at the uniform degree bound $\ell_{\max}=\max_i\ell^{\mathrm{AO}}_i + \max_i\ell^{\mathrm{AO}}_i$ (see \Cref{sec:background:degree-cost}).
(b) ChemP sets the degree bound of each atom's incoming edges from the AO basis functions of the atom and its neighbors, as $\ell_i=\max_{j\in\mathcal N^+(i)}(\ell^{\mathrm{AO}}_i+\ell^{\mathrm{AO}}_j)$ (\Cref{eq:chem-node-cap}).
Then, ChemP balances the reduced computation across GPUs.
In the illustrated NH$_3$ example where $\ell_\mathrm{H}^\mathrm{AO} = 1, \ell_\mathrm{N}^\mathrm{AO}$=3, the SO(2) convolution compute falls by \SI{49}{\percent}.
}
\label{fig:motivation}
\Description{The ammonia example contrasts a uniform degree bound on every edge with lower bounds determined by the atomic orbitals of each destination and its neighbors.}
\end{figure}

As electronic-structure models accommodate a wider range of elements and larger molecules, their edge activations can exceed the memory capacity of a single GPU.
Graph parallelism spreads the edge activations across GPUs (\Cref{sec:background:gp}).
We propose \textbf{Chem}istry-aware graph \textbf{P}arallelism (\textbf{ChemP}), which uses the AO basis functions of each atom and its neighbors to bound its degree and distributes the resulting computation across GPUs (\Cref{fig:motivation}).
In ChemP, a GPU can batch atoms with different angular degree bounds.
However, processing multiple degree bounds on one GPU incurs overhead.
Therefore, grouping atoms by degree bound confines the overhead to the few GPUs whose ranges cross a boundary between degree bounds.
ChemP sorts atoms by degree bound and searches contiguous ranges for the partition that minimizes the fitted time of the slowest GPU.
Across twelve chemically diverse domains from organic molecules to lanthanides, ChemP reduces the training time of a 14.5\,B model by \SI{60.1}{\percent} compared with edge-balancing parallelism.
With ChemP, we train Fock-matrix models ranging from 30.7\,M to 14.5\,B parameters.
Fock-matrix mean absolute error (MAE) decreases monotonically with model size across the benchmarks, and all models outperform \helm{} on both of its released test sets.
Also, the 14.5\,B Fock model reduces DFT SCF computation wall time by \SI{22.0}{\percent} on average for molecules up to 350 atoms, and by \SI{22.7}{\percent} for molecules up to 455 atoms, which is outside the training scale.
Our contributions are:

\begingroup
\setlength{\leftmargini}{1em}
\begin{itemize}
\item We propose ChemP, which reduces SO(2) computation by adapting the degree bound to each atom and balances the resulting costs across GPUs.
For the 14.5\,B model, ChemP reduces training time by \SI{60.1}{\percent} relative to uniform degree edge-balancing (\Cref{tab:gp-effect}).

\item We extend the Fock-matrix training data to 1.07\,M molecules over 83 elements, including lanthanides and open-shell molecules.
Models of 30.7\,M to 14.5\,B parameters trained with ChemP and the extended data improve Fock prediction monotonically with size, and every model has a lower Fock-matrix MAE than the previous state of the art, \helm{}.
The 14.5\,B model lowers it by \SI{91.9}{\percent} and \SI{85.9}{\percent} on \helm{}'s two test sets (\Cref{tab:helm-hamiltonian}).

\item As an SCF initial guess, the Fock matrix predicted by the 14.5\,B model shortens DFT wall time by \SI{22.0}{\percent} on average for molecules having up to 350 atoms.
A similar reduction holds for reference molecules with up to 455 atoms, with an average reduction of \SI{22.7}{\percent} (\Cref{tab:scf-guess}).
\end{itemize}
\endgroup

\endgroup
\section{Background}
\label{sec:background}

\subsection{Problem formulation}
\label{sec:background:problem}
The prediction task maps the molecular input $\mathbf M$ to the converged Kohn--Sham Fock matrices $\Fock^{\sigma}$ in a fixed AO basis, where $\sigma\in\{\alpha,\beta\}$ denotes the electron spin.
For a molecule with $N$ atoms, let $\mathbf M=(\{Z_i\}_{i=1}^{N},\{\mathbf r_i\}_{i=1}^{N},Q,S)$ denote atomic numbers $Z_i\in\mathbb Z_{>0}$, positions $\mathbf r_i\in\mathbb R^3$, net molecular charge $Q\in\mathbb Z$, and total spin $S\in\tfrac12\mathbb Z_{\ge0}$, with spin multiplicity $2S+1$.
Each spatial orbital holds at most one electron of each spin.
A closed-shell molecule ($S=0$) pairs the two spins in every occupied orbital, so $\Fock^{\alpha}=\Fock^{\beta}$.
An open-shell molecule ($S>0$) has unpaired electrons.
Unrestricted Kohn--Sham DFT gives a separate Fock matrix for each spin, with $\Fock^{\alpha}\neq\Fock^{\beta}$ in general.
The model predicts both spins for every molecule.
We omit $\sigma$ where a statement holds for each spin.
Each $\Fock\in\mathbb R^{n_{\mathrm{AO}}\times n_{\mathrm{AO}}}$ is symmetric, where $n_{\mathrm{AO}}=\sum_i n_i$ and $n_i$ is the number of basis functions specified for atom $i$.
We use the def2-TZVPD basis set, which consists of atom-centered Gaussian basis functions~\citep{def2tzvpd,weigend2005}.
Given $\mathbf M$, the model predicts Fock-matrix blocks $\Fock_{ij}\in\mathbb R^{n_i\times n_j}$ for $i=j$ (on-site) and ordered atom pairs within the cutoff distance $r_c$ (off-site).
For training, each block $\Fock_{ij}$ is decomposed into SO(3) irreducible representations (irreps) via Clebsch--Gordan coupling~\citep{helm2025}.
We adopt endpoint-prediction flow matching~\citep{qhflow,qhflow2} with degree-wise standardized irrep targets.
The training loss is the root-mean-square error (RMSE) between the predicted blocks $\hat\Fock^{\sigma}_{ij}$ and the label blocks $\Fock^{\sigma*}_{ij}$,
\begin{equation}
\mathcal L=\sqrt{\frac{\sum_{\sigma\in\{\alpha,\beta\}}\sum_{ij}\left\|\hat\Fock^{\sigma}_{ij}-\Fock^{\sigma*}_{ij}\right\|^2}{2\sum_{ij}n_in_j}},
\end{equation}
where $ij$ runs over the blocks of a training batch.

\subsection{Equivariant model}
\label{sec:background:model}

\paragraph{Representations.}
An equivariant backbone updates node and edge embeddings through successive message-passing layers, followed by an equivariant prediction head~\citep{qhflow2,helm2025}.
We represent the molecular input $\mathbf M$ as a directed graph $\mathcal G=(\mathcal V,\mathcal E)$, where the nodes $\mathcal V=\{i:1\le i\le N\}$ are atoms and the edge set is $\mathcal E=\{(j\to i):i,j\in\mathcal V,\ i\ne j,\ \|\mathbf r_j-\mathbf r_i\| \leq r_c\}$.
Let $\mathcal N(i)=\{j:(j\to i)\in\mathcal E\}$ denote the incoming neighbors of node $i$.
For edge $j\to i$, the subscript $ij$ puts the destination first, matching the row atom in $\Fock_{ij}$.
Let $s=0$ denote the graph input layer and $s=1,\ldots,L$ index the layers.
Node and edge embeddings $\mathbf z_i^{(s)},\mathbf z_{ij}^{(s)}\in\mathbb R^{(k+1)^2\times C}$ carry $C$ channels of irreps of degrees $\ell=0,\ldots,k$, each with $2\ell+1$ orders $m=-\ell,\ldots,\ell$.

\paragraph{Message passing.}
Each layer first updates every node embedding $\mathbf z_i$ from the messages of its incoming edges $(j\to i)$, then updates every edge embedding $\mathbf z_{ij}$ from the updated $\mathbf z_j$ and $\mathbf z_i$.
The message module $f_{\mathrm{msg}}$ applies SO(2) convolutions to its inputs $(\mathbf z_j^{(s-1)},\mathbf z_i^{(s-1)})$~\citep{escn2023}, and $f_{\mathrm{res}}$ combines the messages with the previous embedding $\mathbf z_i^{(s-1)}$ or $\mathbf z_{ij}^{(s-1)}$ through normalization, feed-forward transformations, and residual connections.
A uniform degree backbone computes all node and edge embeddings through the same dataset-wide degree bound $k=\ell_{\max}$.
Its initial embeddings and layer updates are
\begin{equation}
\begin{aligned}
\mathbf z_i^{(0)},\mathbf z_{ij}^{(0)}
&\in\mathbb R^{(\ell_{\max}+1)^2\times C},\\
\mathbf z_i^{(s)}&=f_{\mathrm{res}}^n\!\left(
  \sum_{j\in\mathcal N(i)}
  f_{\mathrm{msg}}^n(\mathbf z_j^{(s-1)},\mathbf z_i^{(s-1)}),
  \mathbf z_i^{(s-1)}\right)
  \in\mathbb R^{(\ell_{\max}+1)^2\times C},
  \quad s=1,\ldots,L,\\
\mathbf z_{ij}^{(s)}&=f_{\mathrm{res}}^e\!\left(
  f_{\mathrm{msg}}^e(\mathbf z_j^{(s)},\mathbf z_i^{(s)}),
  \mathbf z_{ij}^{(s-1)}\right)
  \in\mathbb R^{(\ell_{\max}+1)^2\times C},
  \quad s=1,\ldots,L.
\end{aligned}
\label{eq:backbone-layer}
\end{equation}
Superscripts $n$ and $e$ distinguish the node and edge modules.
For later use, we denote the node and edge updates by $f_{\mathrm{node}}^{(s)}$ and $f_{\mathrm{edge}}^{(s)}$, respectively.
We omit the layer superscript $(s)$ when there is no ambiguity.

\subsection{Cost of SO(2) convolution and the AO basis}
\label{sec:background:degree-cost}
\paragraph{Cost of a uniform degree bound.}
The computational cost of SO(2) convolution grows cubically with the angular degree bound.
In both $f_{\mathrm{node}}$ and $f_{\mathrm{edge}}$, SO(2) convolution aligns each edge with a reference axis~\citep{escn2023}.
This restricts the mixing of node and edge features to channels with the same absolute order $|m|$.
Within each absolute-order group, channels of different angular degrees are linearly combined.
For a degree bound $k$, these degrees range from $|m|$ to $k$, giving $k-|m|+1$ degrees per group.
In the real form each degree pair uses one $C\times C$ matrix multiplication at $m=0$ and four at a nonzero order pair $\pm m$ (\Cref{eq:backbone-so2}).
The $C\times C$ matrix multiplication count per SO(2) convolution on each edge is
\begin{equation}
g(k)=(k+1)^2+4\sum_{m=1}^{k}(k-m+1)^2=\Theta(k^{3}).
\label{eq:num_so2}
\end{equation}
\Cref{eq:backbone-layer} uses the uniform degree bound $k=\ell_{\max}$ on every edge, at $\Theta(\ell_{\max}^3)$ SO(2) computation.
To reduce this cost, EquiformerV2 heuristically keeps only the orders $|m|\le m_{\max}$ with $m_{\max}<\ell_{\max}$ for energy prediction~\citep{equiformerv2}.
This still applies a uniform degree bound.
Here, the order bound $m_{\max}$ is a hyperparameter that sets the cost--accuracy trade-off and is tuned per dataset (\Cref{tab:equiformerv2-orders}).
An irrep of degree $\ell$ has orders up to $|m|=\ell$.
Since energies and forces are low-degree targets of $\ell\in \{0,1\}$, an order bound $m_{\max}$ suits energy and force prediction.
However, high-degree targets such as the Fock matrix contain irreps of degrees $\ell=0,\ldots,8$ with all orders $m=-\ell,\ldots,\ell$ in def2-TZVPD.
This suggests that electronic-structure learning should be bounded by degree $\ell$ rather than order $m$.

\paragraph{Angular degree $\ell$ set by the AO basis.}
We derive degree bounds from the AO basis functions to retain only the degrees needed to represent each Fock-matrix block.
The AO basis assigns angular degrees to each element and thereby bounds the angular degrees of the output Fock blocks.
This basis is not a modeling choice.
Standard basis sets, such as def2-TZVPD~\citep{weigend2005,def2tzvpd} used for our dataset, are designed and benchmarked to provide defined accuracy for each element.
Electronic-structure models predict the Fock matrix in the basis of their DFT labels~\citep{omol25,helm2025}.
AO basis functions of degree $\ell$ cover all $2\ell+1$ orders $m=-\ell,\ldots,\ell$.
We denote the maximum degree of AO basis functions on atom $i$ by $\ell^{\mathrm{AO}}_i$.
Clebsch--Gordan coupling gives the tight block-space degree bound $\ell_{ij}=\ell^{\mathrm{AO}}_i+\ell^{\mathrm{AO}}_j$, including the symmetric on-site block (\Cref{prop:coverage}).
The dataset-wide degree bound is $\ell_{\max}=\max_i\ell^{\mathrm{AO}}_i + \max_i\ell^{\mathrm{AO}}_i$.
Edges with $\ell_{ij}<\ell_{\max}$ are computed above the output degrees their blocks require.

\subsection{Graph parallelism}
\label{sec:background:gp}
Training on large molecules requires graph parallelism to overcome single-GPU memory limits.
For example, a 340-atom molecule in the training dataset contains 79,740 directed edges within a cutoff of $r_c=\SI{12}{\angstrom}$.
Under the 14.5\,B training configuration (\Cref{app:repro}) with uniform degree and no graph parallelism, the estimated peak memory for this molecule is \SI{372}{GB}, exceeding the \SI{192}{GB} memory capacity of a single NVIDIA B200 GPU.
Graph parallelism distributes nodes and their incoming edges across GPUs.

During training, graph parallelism distributes a molecular graph $\mathcal G=(\mathcal V,\mathcal E)$ across $R$ ranks\footnote{In this work, each rank is a parallel process, with one rank per GPU.}~\citep{distequi2025,maloq2026}.
Each rank $r$ owns a subset of nodes $\mathcal V_r$ and their incoming edges $\mathcal E_r$, and exchanges node embeddings with other ranks.
Atom-count partitioning in fairchem~\citep{fairchem} and edge-balancing parallelism in \maloqname{}~\citep{maloq2026} balance the node count $|\mathcal V_r|$ and the edge count $|\mathcal E_r|$ of each rank, respectively.
\maloqname{} also evaluates METIS~\citep{karypis1998metis} to reduce graph cuts and recursive bisection to balance edges while limiting communication neighbors~\citep{maloq2026}.
Existing graph-partitioning strategies balance graph size or cut-edge communication without accounting for $\ell^{\mathrm{AO}}_i$.
The node and edge updates in \Cref{eq:backbone-layer} exchange node embeddings twice per layer ($2L$ times in the forward pass).
Each exchange waits for the last rank to produce its inputs.
With per-atom degree bounds, equal edge counts can leave unequal work and a slower rank can delay the other ranks.

\section{Method}
\label{sec:method}

We derive per-atom degree bounds and balance the remaining work across ranks (\Cref{alg:chem-aware-gp}).

\subsection{Per-atom degree bound}
\label{sec:method:efficient_so2}
For atom $i$, we consider the on-site block $\Fock_{ii}$ and the off-site blocks $\Fock_{ij}$ with $j\in\mathcal N(i)$.
ChemP replaces the dataset-wide degree bound $\ell_{\max}$ with a per-atom degree bound $\ell_i$.
Let $\mathcal N^+(i)=\{i\}\cup\mathcal N(i)$.
We define
\begin{equation}
\ell_i=\max_{j\in\mathcal N^+(i)}\ell_{ij},
\label{eq:chem-node-cap}
\end{equation}
where $\ell_{ij}=\ell^{\mathrm{AO}}_i+\ell^{\mathrm{AO}}_j$ is the degree bound of block $\Fock_{ij}$ (\Cref{sec:background:degree-cost}).

\begin{proposition}[AO output coverage]\label{prop:coverage} For each $j\in\mathcal N^+(i)$, the AO block space of $(i,j)$ has degrees at most $\ell_i$.
At least one such space contains degree $\ell_i$ by the definition in \Cref{eq:chem-node-cap}, so the bound is tight (proof in \Cref{app:proof-coverage}).
\end{proposition}

The node and edge updates now use the destination's degree bound $k=\ell_i$, instead of the dataset-wide uniform degree bound $k=\ell_\mathrm{max}$.
With the per-atom degree bound $\ell_i\le\ell_{\max}$,
the initial embeddings and layer updates are
\begin{equation}
\begin{aligned}
\mathbf z_i^{(0)},\mathbf z_{ij}^{(0)}&\in\mathbb R^{(\ell_i+1)^2\times C}, \\
\mathbf z_i^{(s)}&=f_{\mathrm{res}}^n\!\left(
  \sum_{j\in\mathcal N(i)}
  f_{\mathrm{msg}}^n(\mathbf z_{j,\le\ell_i}^{(s-1)},\mathbf z_i^{(s-1)}),
  \mathbf z_i^{(s-1)}\right)
  \in\mathbb R^{(\ell_i+1)^2\times C},
  \quad s=1,\ldots,L,\\
\mathbf z_{ij}^{(s)}&=f_{\mathrm{res}}^e\!\left(
  f_{\mathrm{msg}}^e(\mathbf z_{j,\le\ell_i}^{(s)},\mathbf z_i^{(s)}),
  \mathbf z_{ij}^{(s-1)}\right)
  \in\mathbb R^{(\ell_i+1)^2\times C},
  \quad s=1,\ldots,L.
\end{aligned}
\label{eq:node-update-bound}
\end{equation}
$\mathbf z_{j,\le\ell_i}$ retains degrees through $\min(\ell_j,\ell_i)$.
Both updates compute messages into $i$ through $\ell_i$, at a cost proportional to $g(\ell_i)$ per edge.
The coefficients of $\mathbf z_i^{(s)}$ and $\mathbf z_{ij}^{(s)}$ above degree $\ell_i$ are excluded from these updates, so \Cref{eq:node-update-bound} learns a different function from \Cref{eq:backbone-layer}, one that uses only degrees within the per-atom degree bounds $\ell_i$.

\paragraph{Degree bounds for embeddings.}
The degree bound for node and edge embeddings can be chosen separately from that required to represent the Fock matrix.
Increasing the embedding degree bound can improve prediction accuracy, but not consistently, as shown in the eSCN energy ablation~\citep[Table~3]{escn2023}.
We show that restricting node and edge embeddings to degree $\ell_i$ still allows approximation of the Fock blocks given the requisite rotation-invariant scalars (\Cref{app:proof-hidden}).
Empirically, per-atom degree bounds reach the same training loss as uniform degree, at \SI{45}{\percent} and \SI{44}{\percent} of the training compute at 230.5\,M and 771\,M, respectively (\Cref{fig:degree-accuracy}).

We define the degree-adaptation ratio $\rho$ for a molecule as the fraction of SO(2) convolution compute retained under per-atom angular-degree bounds $\ell_i$, relative to uniform degree execution at $\ell_{\max}$.
For a graph with $|\mathcal E|>0$, the ratio is
\begin{equation}
\rho=\frac{\sum_{(j\to i)\in\mathcal E}g(\ell_i)}
           {|\mathcal E|\,g(\ell_{\max})}.
\label{eq:compute-ratio}
\end{equation}
\Cref{app:proof-g} gives the exact counts and the two-element composition example.

\subsection{Chemistry-aware Graph Parallelism}
\label{sec:method:gp}

We compute all degree bounds on each molecular graph before batch partitioning.
Otherwise, each rank can underestimate $\ell_i$ by excluding nodes assigned to other ranks.
\Cref{app:proof-exec} describes how the implementation processes several degree bounds on one rank and gives conditions for preserving the outputs and loss gradients of the model trained with the per-atom degree bound.

\paragraph{Choosing the partition.}
Sort all nodes in a batch by $\ell_i$ and form $\mathcal P=(\mathcal V_0,\ldots,\mathcal V_{R-1})$ from contiguous ranges.
Sorting confines the overhead of processing multiple degree bounds to ranks whose ranges cross a boundary between degree bounds.
With $K$ distinct degree bounds, at most $K-1$ ranks process multiple degree bounds.
The fitted computation time of rank $r$ is
\begin{equation}
\widehat T_r(\mathcal P)
 =\sum_{(j\to i)\in\mathcal E_r}\tau_e(\ell_i)
 +\sum_{i\in\mathcal V_r}\tau_v(\ell_i)
+\Omega\bigl(\{(i,\ell_i,|\mathcal N(i)|):i\in\mathcal V_r\}\bigr).
\label{eq:chem-partition}
\end{equation}

The per-edge and per-node time functions
$\tau_e,\tau_v:\{0,\ldots,\ell_{\max}\}\to\mathbb R_{\ge0}$
estimate the respective computation times at each degree bound based on profiling.
In particular, $\tau_e(\ell_i)$ accounts for the execution time of the SO(2) computation characterized by $g(\ell_i)$ in \Cref{eq:num_so2}.
The rank overhead $\Omega$ includes fixed costs (e.g., per-layer kernel launch overhead) and the additional cost of processing multiple degree bounds.
We derive these costs from a linear combination of matrix multiplication times, memory traffic, and fixed operation counts, with coefficients fitted once in a profiling run and reused throughout training (Rank time estimation in \Cref{app:proof-exec}).

Using the fitted rank times, we partition the sorted nodes into $R$ contiguous ranges by solving $\min_{\mathcal P}\max_r\widehat T_r(\mathcal P)$ subject to the per-GPU memory budget $\mathrm{Memory}_r\le\mathrm{Memory}_{\max}$ for all $r$.
We solve this minimization by bisection on a candidate maximum rank time $T$ with a longest-prefix probe~\citep{bokhari1988,pinar2004} (\Cref{app:proof-partition}).
The fitted rank time models the real computation time.
To validate the fitted rank-time model on diverse chemical systems, we select 48 batches across 12 chemical domains (\Cref{tab:gp-effect}).
These domains range from organic molecules to lanthanide complexes.
Each batch contains 14.4 molecules on average.
Across the 48 batches of \Cref{tab:gp-effect}, the mean absolute error in predicted computation time per rank is \SI{64}{ms} (\SI{6.5}{\percent}).
Sorting and bisection take \SI{41}{ms} per batch on average on one CPU thread, compared with a mean GPU wall time of \SI{1.18}{s} per batch.
Since the data-loader workers on CPUs run the partitioning while the GPUs process the previous batch in about \SI{1.2}{s}, the batch times of \Cref{tab:gp-effect,tab:gp-partition} exclude partitioning time without understating the training time.

\paragraph{Exchanging node embeddings.}
Every rank receives all node embeddings via \texttt{AllGather}: normalized embeddings $\mathbf z_j^{(s-1)}$ for the node update and $\mathbf z_j^{(s)}$ for the edge update.
Each rank selects the embeddings of its source nodes by node index.
Edge embeddings are stored and updated on the rank that owns their destination node.
Since \texttt{AllGather} exchanges equal-size blocks, each rank pads its node rows with zeros to the largest rank's row count, and the blocks are exchanged in bf16.
In the backward pass, \texttt{ReduceScatter} sums gradients in fp32 at the node owners (\Cref{alg:chem-aware-gp}).

\begin{algorithm}[!htbp]
\caption{Chemistry-aware graph Parallelism with Per-atom Degree Bounds.}
\label{alg:chem-aware-gp}
\begin{algorithmic}[1]
\renewcommand{\algorithmiccomment}[1]{\hfill$\triangleright$\,\textit{#1}}
\renewcommand{\algorithmicrequire}{\textbf{Input:}}
\REQUIRE Batch $\{(\mathbf M_b,\{(i,\ell_i):i\in\mathcal V_b\})\}_{b=1}^{B}$, rank count $R$. \\
\hspace*{\algorithmicindent}Fitted cost $\widehat T$, $\mathrm{Memory}$, $\mathrm{Memory}_{\max}$.
\STATE Sort all nodes in the batch by $\ell_i$.
\STATE Find partition $\mathcal P \gets \arg\min_{\mathcal P}\max_r \widehat T_r(\mathcal P)
\ \mathrm{s.t.}\ 
\mathrm{Memory}_r \le \mathrm{Memory}_{\max}$
\COMMENT{edge-balancing: $\mathcal P \gets \arg\min_{\mathcal P}\max_r|\mathcal E_r|$}
\STATE Assign nodes $\mathcal V_r$ and their incoming edges $\mathcal E_r$ to each rank $r$ according to $\mathcal P$.
\FOR{each rank $r=0,\ldots,R-1$ \textbf{in parallel}}
\STATE Initialize $\mathbf z_i^{(0)},\mathbf z_{ij}^{(0)}$.
\FOR{layer $s=1,\ldots,L$}
\STATE Gather previous node embeddings $\mathbf z_{\mathcal V}^{(s-1)}\leftarrow\texttt{AllGather}(\mathbf z_{\mathcal V_r}^{(s-1)})$.
\STATE Apply the node update $f_{\mathrm{node}}^{(s)}$ through $\ell_i$, yielding $\mathbf z_i^{(s)}$. \COMMENT{uniform degree: $\mathbf z_{\le\ell_{\max}}$}
\STATE Gather updated node embeddings $\mathbf z_{\mathcal V}^{(s)}\leftarrow\texttt{AllGather}(\mathbf z_{\mathcal V_r}^{(s)})$.
\STATE Apply the edge update $f_{\mathrm{edge}}^{(s)}$ through $\ell_i$, yielding $\mathbf z_{ij}^{(s)}$. \COMMENT{uniform degree: $\mathbf z_{\le\ell_{\max}}$}
\ENDFOR
\STATE Decode on-site and off-site blocks on their owners.
\STATE In the backward pass, reverse each gather with \texttt{ReduceScatter}.
\ENDFOR
\end{algorithmic}
\end{algorithm}

\subsection{Dataset}
\label{sec:method:dataset}
\begin{figure}[!ht]
\centering
\begin{minipage}[c]{0.49\linewidth}
\begin{subfigure}{\linewidth}
\centering
\includegraphics[width=\linewidth]{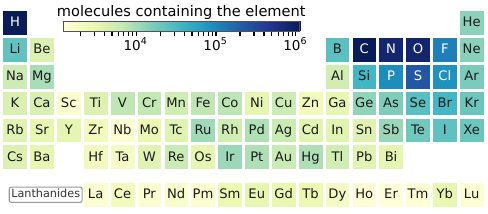}
\caption{Molecules containing each element.}
\end{subfigure}
\end{minipage}\hfill
\begin{minipage}[c]{0.49\linewidth}
\begin{subfigure}{\linewidth}
\centering
\includegraphics[width=\linewidth]{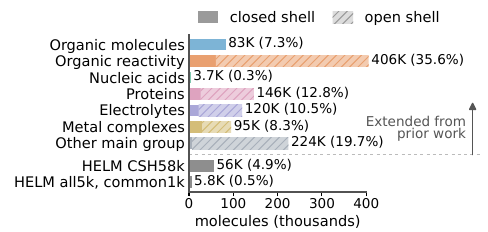}
\caption{Molecules by chemical category and shell.}
\end{subfigure}

\vspace{6pt}
\begin{subfigure}{\linewidth}
\centering
\includegraphics[width=\linewidth]{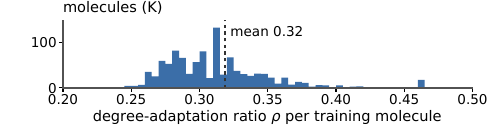}
\caption{Degree-adaptation ratio $\rho$.}
\end{subfigure}
\end{minipage}
\caption{Fock dataset of 1.14\,M molecules.
(a) Molecules containing each element.
All elements from H to Bi are present, including the lanthanides absent from the \helm{} training set.
(b) Molecules by chemical category and shell (closed: spin multiplicity 1; open: above 1).
The \helm{} training set is closed-shell only.
(c) Distribution of the degree-adaptation ratio $\rho$ (\Cref{eq:compute-ratio}) over the 1.07\,M training molecules, with mean 0.32 and standard deviation 0.05.}
\label{fig:dataset}
\Description{The dataset spans elements from hydrogen to bismuth. The category counts distinguish open and closed shells, and the distribution of degree-adaptation ratios is centered near 0.32.}
\end{figure}

The Fock dataset contains 1.14\,M closed- and open-shell molecules, with 1.07\,M for training, 20\,K for validation, and 46\,K for testing (\Cref{fig:dataset}).
The dataset combines curated OMol25 geometries~\citep{omol25} with ORCA labels~\citep{orca6} and the OMol\_CSH Fock data released by \citet{helm2025}, all at the $\omega$B97M-V/def2-TZVPD level of theory~\citep{wb97mv,def2tzvpd,weigend2005}.
We represent the Fock-matrix target in the coupled-irrep block layout of \citet{helm2025}.
We assign all molecules with the same molecular formula to the same internal split, regardless of conformation, charge, or spin.
We additionally evaluate on the released \helm{} test archives~\citep{helm2025}, CSH\_common\_1k and CSH\_all\_5k.
The molecules cover all 83 elements from H to Bi, including the lanthanides, which the \helm{} training set does not contain (\Cref{fig:dataset}a).
The 1.14\,M molecules span seven chemical categories, and \SI{74}{\percent} of the molecules are open-shell, whereas the \helm{} training set is closed-shell only (\Cref{fig:dataset}b).
Over the training molecules, the degree-adaptation ratio $\rho$ has a mean of 0.32 and a standard deviation of 0.05 (\Cref{fig:dataset}c).
Per-atom degree bounds therefore remove about \SI{68}{\percent} of the SO(2) convolution compute of uniform degree on a typical training molecule, and the narrow spread of $\rho$ means that the reduction varies little between training molecules.

\section{Experiments}
\label{sec:exp}

This section reports ChemP's computational benefits and prediction accuracy across model sizes.

\subsection{Setup}
\label{sec:exp:setup}

\paragraph{Evaluation metrics.}
We use mean absolute error (MAE) of reconstructed AO-basis Fock matrices for comparison with \helm{} and root-mean-square error (RMSE) on 20\,K validation molecules (\Cref{app:data}).
We calculate the Fock MAE and RMSE for each molecule as
$\mathrm{MAE}=\frac{1}{2n_{\mathrm{AO}}^2}
\sum_{\sigma\in\{\alpha,\beta\}}\sum_{\mu,\nu=1}^{n_{\mathrm{AO}}}
\left|\hat{F}^{\sigma}_{\mu\nu}-F^{\sigma*}_{\mu\nu}\right|$
and
$\mathrm{RMSE}=\left(\frac{1}{2n_{\mathrm{AO}}^2}
\sum_{\sigma\in\{\alpha,\beta\}}\sum_{\mu,\nu=1}^{n_{\mathrm{AO}}}
\left(\hat{F}^{\sigma}_{\mu\nu}-F^{\sigma*}_{\mu\nu}\right)^2\right)^{1/2}$,
respectively, where $\mu$ and $\nu$ index the AO basis functions.
We average each metric over molecules.
For evaluation, we set $\hat\Fock_{ij}^{\sigma}=\mathbf{0}$ for $\|\mathbf r_i-\mathbf r_j\|>r_c$ and symmetrize each reconstructed matrix as $\hat\Fock^{\sigma}\leftarrow(\hat\Fock^{\sigma}+(\hat\Fock^{\sigma})^\top)/2$.
We evaluate both metrics against the full reference matrix $\Fock^{\sigma*}$, including blocks beyond the cutoff.

\begin{table*}[!b]
\caption{Training cost per batch for ChemP and \maloqname{} on eight B200 GPUs with the 14.5\,B model.
To cover diverse chemical systems, we select 48 batches across twelve chemical domains ranging from organic molecules to lanthanide complexes.
We report the mean $\pm$ standard deviation over four batches per domain.
Parentheses give the change of ChemP relative to \maloqname{}.
Right: expected SO(2) convolution compute reduction $100\,(1-\rho)$ per domain (bar: mean, line: $\pm$ standard deviation), with the degree-adaptation ratio $\rho$ (\Cref{eq:compute-ratio}) computed per batch.}
\label{tab:gp-effect}
\centering
\begin{minipage}[t]{0.625\textwidth}
\vspace{0pt}
\scriptsize
\setlength{\tabcolsep}{2.5pt}
\begin{tabular}{@{}lrrrr@{}}
\toprule
 & \multicolumn{2}{c}{Total compute ($10^{15}$ FLOPs, $\downarrow$)} & \multicolumn{2}{c}{Time per batch (s, $\downarrow$)} \\
\cmidrule(lr){2-3}\cmidrule(lr){4-5}
Chemical domain & \maloqname{} & ChemP & \maloqname{} & ChemP \\
\midrule
\multicolumn{5}{@{}l}{\emph{Non-lanthanides}} \\
\quad Organic molecules & 15.5{\scriptsize$\,\pm0.6$} & 5.3{\scriptsize$\,\pm0.4$} ($-$66.0\%) & 2.92{\scriptsize$\,\pm0.12$} & 1.09{\scriptsize$\,\pm0.06$} ($-$62.8\%) \\
\quad Organic reactivity & 15.7{\scriptsize$\,\pm0.7$} & 5.5{\scriptsize$\,\pm0.2$} ($-$65.0\%) & 2.97{\scriptsize$\,\pm0.09$} & 1.12{\scriptsize$\,\pm0.03$} ($-$62.2\%) \\
\quad Proteins & 15.2{\scriptsize$\,\pm1.0$} & 5.3{\scriptsize$\,\pm0.4$} ($-$65.0\%) & 2.86{\scriptsize$\,\pm0.17$} & 1.10{\scriptsize$\,\pm0.06$} ($-$61.7\%) \\
\quad Nucleic acids & 15.7{\scriptsize$\,\pm0.6$} & 5.7{\scriptsize$\,\pm0.3$} ($-$63.8\%) & 2.98{\scriptsize$\,\pm0.11$} & 1.19{\scriptsize$\,\pm0.05$} ($-$60.0\%) \\
\quad Electrolytes & 15.6{\scriptsize$\,\pm1.1$} & 5.1{\scriptsize$\,\pm0.4$} ($-$67.4\%) & 2.94{\scriptsize$\,\pm0.19$} & 1.06{\scriptsize$\,\pm0.06$} ($-$63.8\%) \\
\quad Transition-metal complexes & 15.6{\scriptsize$\,\pm0.4$} & 5.5{\scriptsize$\,\pm0.2$} ($-$65.0\%) & 2.94{\scriptsize$\,\pm0.07$} & 1.12{\scriptsize$\,\pm0.03$} ($-$62.0\%) \\
\quad Non-covalent clusters & 15.2{\scriptsize$\,\pm1.0$} & 4.7{\scriptsize$\,\pm0.4$} ($-$69.1\%) & 2.87{\scriptsize$\,\pm0.17$} & 1.02{\scriptsize$\,\pm0.08$} ($-$64.5\%) \\
\midrule
\multicolumn{5}{@{}l}{\emph{Lanthanides}} \\
\quad Lanthanide complexes & 16.1{\scriptsize$\,\pm0.2$} & 7.3{\scriptsize$\,\pm0.2$} ($-$54.3\%) & 3.09{\scriptsize$\,\pm0.03$} & 1.44{\scriptsize$\,\pm0.03$} ($-$53.3\%) \\
\quad Lanthanide electrolytes & 15.0{\scriptsize$\,\pm1.4$} & 5.4{\scriptsize$\,\pm0.5$} ($-$63.8\%) & 2.86{\scriptsize$\,\pm0.24$} & 1.13{\scriptsize$\,\pm0.08$} ($-$60.3\%) \\
\quad Metal-organics, soft donors & 15.5{\scriptsize$\,\pm0.3$} & 6.4{\scriptsize$\,\pm0.2$} ($-$59.0\%) & 2.97{\scriptsize$\,\pm0.05$} & 1.29{\scriptsize$\,\pm0.02$} ($-$56.8\%) \\
\quad Metal-organics, hard donors & 15.6{\scriptsize$\,\pm0.3$} & 6.3{\scriptsize$\,\pm0.4$} ($-$59.8\%) & 2.97{\scriptsize$\,\pm0.07$} & 1.27{\scriptsize$\,\pm0.05$} ($-$57.3\%) \\
\quad Metal reaction paths & 15.7{\scriptsize$\,\pm0.3$} & 6.3{\scriptsize$\,\pm0.5$} ($-$60.1\%) & 3.01{\scriptsize$\,\pm0.06$} & 1.27{\scriptsize$\,\pm0.08$} ($-$57.7\%) \\
\midrule
All 48 batches & 15.5{\scriptsize$\,\pm0.7$} & \textbf{5.7{\scriptsize$\,\pm0.8$} ($-$63.1\%)} & 2.95{\scriptsize$\,\pm0.13$} & \textbf{1.18{\scriptsize$\,\pm0.13$} ($-$60.1\%)} \\
\bottomrule
\end{tabular}
\end{minipage}\hspace{1.5em}
\begin{minipage}[t]{0.25\textwidth}
\vspace{0pt}
\includegraphics[width=\linewidth]{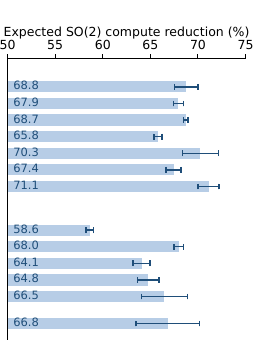}
\end{minipage}
\end{table*}

\paragraph{Parallelism comparison.}
We compare ChemP with the \maloqname{} baseline in the same training implementation, so that the two differ only in degree bound and graph parallelism.
The comparison uses one node of eight NVIDIA B200 GPUs and the 14.5\,B model (16 layers, $C=512$, $\ell_{\max}=8$, cutoff $r_c=$\SI{12}{\angstrom}) in bf16 mixed precision.
The \maloqname{} baseline~\citep{maloq2026} executes a uniform degree bound $k=8$  on every rank with edge-balancing parallelism.
On the other hand, ChemP uses per-atom degree bounds $\ell_i$ and partitions the graph by estimated rank times (\Cref{sec:method:gp}).
Each batch in this comparison uses the same batch size as in training (\Cref{app:repro}).
We measure the times for the forward pass, activation recomputation, and backward pass for each batch within a full training step.
All methods in the parallelism comparison use Fully Sharded Data Parallel (FSDP)~\citep{fsdp2023}, the same global batch budget as training, and activation checkpointing across all 16 layers (\Cref{app:repro}).
To cover diverse chemical systems, we select 48 batches of training molecules, four from each of twelve chemical domains ranging from organic molecules to lanthanide complexes.
We report the median of repeated measurements in three independent runs (\Cref{app:repro}).

\setlength{\intextsep}{7pt plus 2pt minus 2pt}
\setlength{\textfloatsep}{7pt plus 2pt minus 2pt}

\subsection{Parallelism efficiency and model training}
\label{sec:exp:cost}

In the full 14.5\,B training step on eight GPUs, ChemP reduces both the compute and the training time in every chemical domain, relative to prior edge-balancing parallelism (\Cref{tab:gp-effect}).
Over the 48 batches, the total compute per batch falls by \SI{63.1}{\percent} and the mean time per batch by \SI{60.1}{\percent}.
The compute reduction follows the expected reduction $100\,(1-\rho)$\,\%.
This depends on the batch's chemical composition, ranging from \SI{54.3}{\percent} for lanthanide complexes to \SI{69.1}{\percent} for non-covalent clusters.
The reduction in total compute is smaller than the expected reduction in SO(2) computation because ranks with multiple degree bounds incur additional computation (\Cref{sec:method:gp}) and total compute includes operations outside the SO(2) convolutions.
The time reduction ranges from \SI{53.3}{\percent} to \SI{64.5}{\percent} across the same domains.
Although the 48 batches are drawn from chemically representative domains, the mean $\rho$ of the 48 batches, 0.33, is close to the mean of 0.32 over the full training set (\Cref{fig:dataset}c).

\begin{table*}[!ht]
\caption{Ablation of per-atom degree bounds and graph partitioning on the same 48 batches as in \Cref{tab:gp-effect}, with the 14.5\,B model on eight B200 GPUs.
Under edge-balancing parallelism, \maloqname{} uses a uniform degree bound of 8.
We also report results for two stronger intermediate baselines using per-batch and per-atom degree bounds, respectively.
ChemP combines per-atom degree bounds with graph partitioning based on predicted rank time.
Compute imbalance is the ratio of the slowest rank's compute time to the mean across ranks, excluding communication.
We report the mean over four batches per domain.}
\label{tab:gp-partition}
\centering
\scriptsize
\setlength{\tabcolsep}{2.5pt}
\begin{tabular}{@{}l*{12}{r}@{}}
\toprule
 & \multicolumn{4}{c}{Total compute ($10^{15}$ FLOPs, $\downarrow$)}
 & \multicolumn{4}{c}{\shortstack{Compute imbalance ($\downarrow$)\\slowest rank / mean rank}}
 & \multicolumn{4}{c}{Time per batch (s, $\downarrow$)} \\
\cmidrule(lr){2-5}\cmidrule(lr){6-9}\cmidrule(lr){10-13}
 & \multicolumn{3}{c}{Edge-balancing} & \multicolumn{1}{c}{ChemP}
 & \multicolumn{3}{c}{Edge-balancing} & \multicolumn{1}{c}{ChemP}
 & \multicolumn{3}{c}{Edge-balancing} & \multicolumn{1}{c}{ChemP} \\
\cmidrule(lr){2-4}\cmidrule(lr){5-5}\cmidrule(lr){6-8}\cmidrule(lr){9-9}\cmidrule(lr){10-12}\cmidrule(lr){13-13}
Chemical domain
 & \maloqname{} & Per-batch & Per-atom & Per-atom
 & \maloqname{} & Per-batch & Per-atom & Per-atom
 & \maloqname{} & Per-batch & Per-atom & Per-atom \\
\midrule
\multicolumn{13}{@{}l}{\emph{Non-lanthanides}} \\
\quad Organic molecules & 15.5 & 7.4 & 5.3 & 5.3 & 1.03 & 1.05 & 1.31 & 1.03 & 2.92 & 1.33 & 1.34 & 1.09 \\
\quad Organic reactivity & 15.7 & 7.4 & 5.7 & 5.5 & 1.03 & 1.05 & 1.26 & 1.02 & 2.97 & 1.36 & 1.35 & 1.12 \\
\quad Proteins & 15.2 & 7.2 & 5.4 & 5.3 & 1.03 & 1.05 & 1.29 & 1.03 & 2.86 & 1.30 & 1.31 & 1.10 \\
\quad Nucleic acids & 15.7 & 7.5 & 5.8 & 5.7 & 1.02 & 1.04 & 1.25 & 1.04 & 2.98 & 1.38 & 1.38 & 1.19 \\
\quad Electrolytes & 15.6 & 7.4 & 5.2 & 5.1 & 1.03 & 1.05 & 1.34 & 1.02 & 2.94 & 1.34 & 1.35 & 1.06 \\
\quad Transition-metal complexes & 15.6 & 7.4 & 5.7 & 5.5 & 1.03 & 1.04 & 1.26 & 1.02 & 2.94 & 1.34 & 1.35 & 1.12 \\
\quad Non-covalent clusters & 15.2 & 7.2 & 4.8 & 4.7 & 1.03 & 1.05 & 1.39 & 1.04 & 2.87 & 1.32 & 1.32 & 1.02 \\
\midrule
\multicolumn{13}{@{}l}{\emph{Lanthanides}} \\
\quad Lanthanide complexes & 16.1 & 16.1 & 7.8 & 7.3 & 1.04 & 1.05 & 2.06 & 1.07 & 3.09 & 2.76 & 2.75 & 1.44 \\
\quad Lanthanide electrolytes & 15.0 & 15.0 & 6.3 & 5.4 & 1.03 & 1.04 & 2.30 & 1.02 & 2.86 & 2.55 & 2.53 & 1.13 \\
\quad Metal-organics, soft donors & 15.5 & 15.5 & 6.8 & 6.4 & 1.04 & 1.05 & 2.25 & 1.03 & 2.97 & 2.66 & 2.65 & 1.29 \\
\quad Metal-organics, hard donors & 15.6 & 15.6 & 6.7 & 6.3 & 1.04 & 1.05 & 2.27 & 1.04 & 2.97 & 2.66 & 2.64 & 1.27 \\
\quad Metal reaction paths & 15.7 & 15.7 & 6.6 & 6.3 & 1.04 & 1.05 & 2.31 & 1.04 & 3.01 & 2.70 & 2.68 & 1.27 \\
\midrule
All 48 batches & 15.5 & 10.8 & 6.0 & 5.7 & 1.03 & 1.05 & 1.69 & 1.03 & 2.95 & 1.89 & 1.89 & 1.18 \\
\bottomrule
\end{tabular}
\end{table*}

\enlargethispage{\baselineskip}

\paragraph{Partition ablation.}
To isolate the effects of per-atom degree bounds and graph partitioning, we implement two intermediate baselines that extend edge-balancing parallelism with per-batch and per-atom degree bounds (\Cref{tab:gp-partition}).
These stronger baselines provide a more comprehensive understanding of how each component of ChemP contributes to the overall speedup.
The per-batch baseline uses $k=\max_{j\in\bigcup_{b=1}^{B}\mathcal V_b}\ell_j$ for all atoms, whereas the per-atom baseline uses $k=\ell_i$ for each atom $i$.

Replacing per-batch degree bounds with per-atom degree bounds reduces total compute per batch from $10.8\times10^{15}$ to $6.0\times10^{15}$ FLOPs ($-$\SI{44.2}{\percent}).

However, with the partition unchanged, a rank processing the largest degree bound in the batch performs the same amount of SO(2) computation under both configurations.
Thus, the mean compute time across ranks decreases while the slowest rank's compute time remains nearly unchanged.
Consequently, compute imbalance increases from 1.05 to 1.69, and both baselines take \SI{1.89}{s} per batch on average.

By assigning fewer edges to ranks processing higher degree bounds, ChemP reduces compute imbalance from 1.69 to 1.03 and the mean time per batch from \SI{1.89}{s} to \SI{1.18}{s} ($-$\SI{38}{\percent}).

Balancing the theoretical SO(2) computation across ranks without profiling is also possible.
However, this approach overlooks additional costs, such as matrix multiplications incurred by processing multiple degree bounds on a rank.
To account for these costs, we use the fitted rank time described in \Cref{eq:chem-partition}.
This reduces the mean time per batch from \SI{1.74}{s} to \SI{1.18}{s} ($-$\SI{32.4}{\percent}, Appendix \Cref{tab:partition-cost}).
Additional results are in Appendix \Cref{tab:gp-constructed}

\begin{figure}[!ht]
\begin{minipage}[t]{0.52\linewidth}
\vspace{0pt}
\makeatletter
\def\@captype{table}
\makeatother
\captionof{table}{Sensitivity of predictions to the parallelism configuration, measured with the 14.5\,B model.
Each entry gives the relative difference $100\,\lVert\mathbf y-\mathbf y_{\mathrm{ref}}\rVert_2/\lVert\mathbf y_{\mathrm{ref}}\rVert_2$ (\%) between two evaluations that differ only in the named factor, for the outputs of an all-domain batch and the training-loss gradient of a three-molecule batch.
GPU-count rows compare with one GPU.
The other rows change one factor at eight GPUs.
In the last block, the gradient is that of one molecule's loss, computed alone and in its batch.}
\label{tab:configuration-sensitivity}
\centering
\footnotesize
\setlength{\tabcolsep}{1pt}
\begin{tabular}{@{}lrr@{}}
\toprule
Changed factor & Outputs (\%) & Gradient (\%) \\
\midrule
Repeat (batch loss) & 0.16--0.17 & 0.10 \\
\midrule
GPUs, 1 $\to$ 2 & 0.22 & 0.15 \\
GPUs, 1 $\to$ 4 & 0.22 & 0.17 \\
GPUs, 1 $\to$ 8 & 0.22 & 0.18 \\
ChemP $\to$ edge-balancing parallelism & 0.21 & 0.18 \\
Order reversed & 0.19 & 0.13 \\
\midrule
Repeat (molecule loss) & 0.14--0.15 & 0.14--0.15 \\
Alone $\to$ in batch & 0.21 & 0.25--0.26 \\
\bottomrule
\end{tabular}
\end{minipage}\hfill
\begin{minipage}[t]{0.44\linewidth}
\vspace{0pt}
\centering
\includegraphics[width=\linewidth]{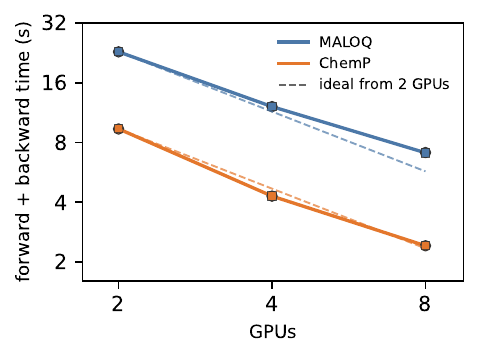}
\caption{Strong scaling of the 14.5\,B model: time of the forward pass, loss, and backward pass for four batches on 2, 4, and 8 B200 GPUs.
Each batch has a maximum degree bound of 6 and uses half the batch size of \Cref{tab:gp-effect}. We replicate the model weights on each GPU.}
\label{fig:gp-effect}
\end{minipage}
\Description{Both methods take less time with more GPUs. At eight GPUs, ChemP takes about 2.4 seconds for four batches and the uniform baseline takes about 7.1 seconds.}
\end{figure}

We further evaluate strong scaling on two, four, and eight GPUs (\Cref{fig:gp-effect}).
Since the full training configuration does not fit on fewer than eight GPUs, we halve the batch size of \Cref{tab:gp-effect} and replicate the model weights on each GPU for four batches (\Cref{app:repro}).
At eight GPUs, ChemP takes \SI{2.41}{\second} for the four batches against 7.08--\SI{7.12}{\second} for the \maloqname{} baseline.
From two to four GPUs, ChemP speeds up by $2.18\times$, more than the GPU ratio, whereas the baseline speeds up by $1.89\times$.
In all four batches, increasing the GPU count from two to four reduces the computational overhead of processing multiple degree bounds on a rank.

\enlargethispage{\baselineskip}
\paragraph{Prediction sensitivity analysis.}
Changing the parallelism configuration changes the 14.5\,B model's outputs by the same order as repeated evaluations do (\Cref{tab:configuration-sensitivity}).
The output difference remains at \SI{0.22}{\percent} on two, four, and eight GPUs relative to one GPU, close to the \SIrange{0.16}{0.17}{\percent} observed between repeated evaluations.
The training-loss gradient difference increases slightly from \SI{0.15}{\percent} to \SI{0.18}{\percent}, an increase of 0.03 percentage points, less than one-third of the \SI{0.10}{\percent} difference between repeated evaluations.

\begin{figure}[!ht]
\centering
\begin{subfigure}[b]{0.49\linewidth}
\centering
\includegraphics[width=\linewidth]{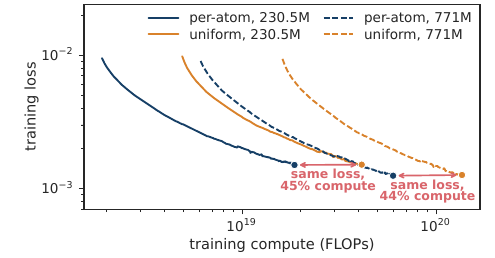}
\caption{Training loss against cumulative compute.}
\end{subfigure}\hfill
\begin{subfigure}[b]{0.49\linewidth}
\centering
\includegraphics[width=\linewidth]{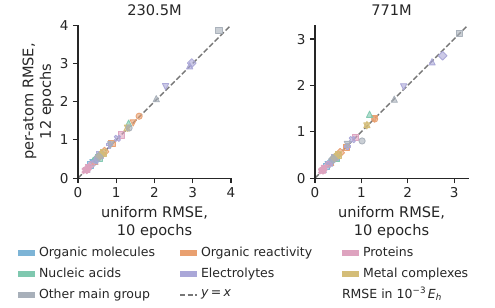}
\caption{Test RMSE of the 40 source domains.}
\end{subfigure}
\caption{Comparison of per-atom-degree and uniform degree training of the 230.5\,M and 771\,M models.
(a) Training loss against cumulative compute, the total FLOPs measured as in \Cref{tab:gp-effect} and summed over the training steps.
The training loss is the moving average logged during training, averaged over one epoch.
Markers show the per-atom runs after 12 epochs and the uniform degree runs after 10 epochs, which reach the same training loss and are compared in (b).
Per-atom degree reaches the matched loss with \SI{45}{\percent} of the compute at 230.5\,M and \SI{44}{\percent} at 771\,M.
(b) Test RMSE of the 40 source domains for each model size, uniform degree after 10 epochs ($x$) against per-atom degree after 12 epochs ($y$).
The dashed line marks equal RMSE.}
\label{fig:degree-accuracy}
\Description{The per-atom models reach the matched training loss with less than half the compute. The scatter plots compare the resulting test errors with those of uniform-degree models across 40 domains.}
\end{figure}

\begin{table*}[!b]
\caption{Fock-matrix RMSE / MAE ($10^{-3}E_h$, molecule mean) on four test sets.
CSH\_common\_1k covers eight common elements and CSH\_all\_5k 58 elements.
CSH\_organic\_2.5k emphasizes organic sources and CSH\_58k metal-complex and electrolyte sources.
The MAEs of \helm{} are taken from \citet{helm2025}.
Dashes mark unavailable results.
Bold marks the best value in each column.
The rows under ``Trained with ChemP'' are our models, trained with ChemP on the 1.07\,M training molecules (\Cref{sec:method:dataset}).}
\label{tab:helm-hamiltonian}
\centering
\footnotesize
\setlength{\tabcolsep}{3pt}
\begin{tabular}{@{}rl*{4}{rr}@{}}
\toprule
 & & \multicolumn{2}{c}{Common element} & \multicolumn{2}{c}{Broad element} & \multicolumn{2}{c}{Organic} & \multicolumn{2}{c}{Metal and electrolyte} \\
 & & \multicolumn{2}{c}{CSH\_common\_1k} & \multicolumn{2}{c}{CSH\_all\_5k} & \multicolumn{2}{c}{CSH\_organic\_2.5k} & \multicolumn{2}{c}{CSH\_58k} \\
\cmidrule(lr){3-4}\cmidrule(lr){5-6}\cmidrule(lr){7-8}\cmidrule(lr){9-10}
Params & Trainset size & RMSE & MAE & RMSE & MAE & RMSE & MAE & RMSE & MAE \\
\midrule
\rowcolor{black!8}\multicolumn{10}{@{}l}{\helm{}~\citep{helm2025}} \\
85\,M & $\phantom{\}}$\,56\,K & --- & 0.962 & --- & 2.122 & --- & --- & --- & --- \\
\midrule
\rowcolor{black!8}\multicolumn{10}{@{}l}{Trained with ChemP} \\
30.7\,M & \,1.07\,M & 0.791 & 0.299 & 3.109 & 0.996 & 1.060 & 0.465 & 2.703 & 0.958 \\
230.5\,M & \,1.07\,M& 0.344 & 0.136 & 1.781 & 0.528 & 0.489 & 0.215 & 1.398 & 0.478 \\
771\,M & \,1.07\,M& 0.253 & 0.100 & 1.444 & 0.402 & 0.368 & 0.160 & 1.089 & 0.356 \\
3.56\,B & \,1.07\,M& 0.221 & 0.084 & 1.259 & 0.330 & 0.314 & 0.132 & 0.910 & 0.284 \\
14.5\,B & \,1.07\,M& \textbf{0.209} & \textbf{0.078} & \textbf{1.128} & \textbf{0.299} & \textbf{0.298} & \textbf{0.123} & \textbf{0.821} & \textbf{0.260} \\
\bottomrule
\end{tabular}
\end{table*}

\paragraph{Accuracy of per-atom degree bounds.}
Per-atom degree bounds suffice for approximating the Fock blocks under the conditions of \Cref{app:proof-hidden}.
We compare the prediction accuracy and training compute of per-atom and uniform degree bounds (\Cref{fig:degree-accuracy}).
Empirically, the per-atom models reach the same training loss as the uniform degree models in 12 epochs instead of 10.
This suggests a trade-off between the number of angular degrees used to represent each molecule and the number of parameter updates needed to approximate its Fock matrix.
However, despite the two additional epochs, the training compute required to reach the same training loss falls to \SI{45}{\percent} of that of the uniform degree models at 230.5\,M and \SI{44}{\percent} at 771\,M (\Cref{fig:degree-accuracy}a).
At the two end points, the test RMSE of the per-atom model is \SI{1.0}{\percent} above that of the uniform degree model at 230.5\,M and \SI{2.3}{\percent} below at 771\,M, across the 40 source domains, whose element compositions set different angular-degree bounds (\Cref{fig:degree-accuracy}b).

\begin{figure*}[!t]
\centering
\begin{subfigure}{0.4\linewidth}
\centering
\includegraphics[width=\linewidth]{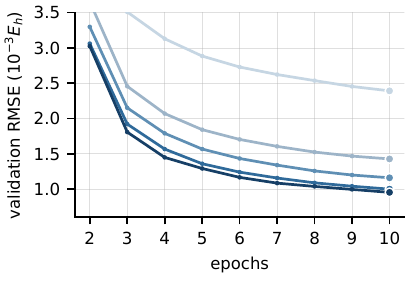}
\caption{Validation AO RMSE.}
\label{fig:scaling-epochs}
\end{subfigure}
\begin{subfigure}{0.4\linewidth}
\hspace{10pt}
\centering
\includegraphics[width=\linewidth]{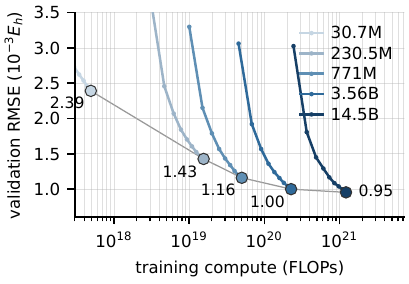}
\caption{Validation RMSE against cumulative compute.}
\label{fig:scaling-compute}
\end{subfigure}

\vspace{4pt}
\begin{subfigure}[b]{0.48\textwidth}
\centering
\includegraphics[width=\linewidth]{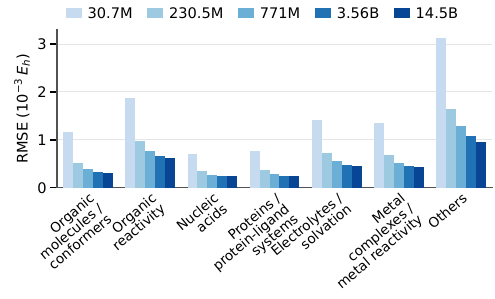}
\caption{Closed-shell molecules.}
\label{fig:benchmark-domains-closed}
\end{subfigure}\hfill
\begin{subfigure}[b]{0.48\textwidth}
\centering
\includegraphics[width=\linewidth]{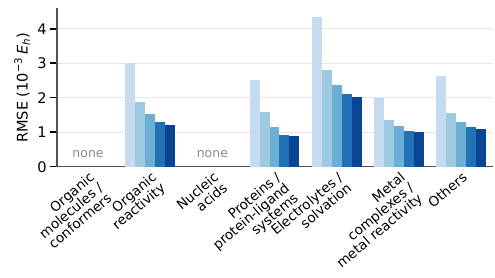}
\caption{Open-shell molecules.}
\label{fig:benchmark-domains-open}
\end{subfigure}
\caption{Model-size scaling.
(a, b) Validation AO RMSE ($10^{-3}E_h$, molecule mean) against epochs and against cumulative training compute.
(c, d) Validation AO RMSE of the seven chemical categories after 10 epochs, for closed-shell and open-shell molecules.
Each category pools its source domains.
\Cref{fig:benchmark-domains-full} shows the 40 source domains.}
\label{fig:scaling}
\Description{Validation errors are plotted against training epochs and cumulative compute. Separate panels compare model sizes across seven categories of closed-shell and open-shell molecules.}
\end{figure*}

\paragraph{Prediction accuracy across model sizes.}
Prediction accuracy improves monotonically with model size.
We train Fock models of five sizes from 30.7\,M to 14.5\,B parameters, scaling depth and width together at a width-to-depth ratio of 32, with the same dataset, split, and training hyperparameters (\Cref{app:repro}).
The validation RMSE decreases with model size at every plotted epoch (\Cref{fig:scaling}a), and each larger model reaches a lower RMSE with more training compute (\Cref{fig:scaling}b).
On the held-out \helm{} test sets, the error also decreases monotonically with model size, and every model has lower MAE than \helm{}, including the 30.7\,M model with fewer parameters than \helm{}'s 85\,M (\Cref{tab:helm-hamiltonian}).
The lower MAE of the 30.7\,M model than \helm{} suggests that the larger training set contributes to the improvement.
Since the \helm{} training set contains only closed-shell molecules without lanthanides (\Cref{fig:dataset}), we also evaluate the models beyond the \helm{} training chemistry, on the seven chemical categories of our validation split for closed-shell (\Cref{fig:benchmark-domains-closed}) and open-shell molecules (\Cref{fig:benchmark-domains-open}) and on their 40 source domains (\Cref{fig:benchmark-domains-full}), which include lanthanides (\Cref{fig:dataset}).
To our knowledge, this is the first demonstration of consistent improvements in Fock-matrix prediction accuracy as model size scales from millions to over 10\,B parameters.
We observe this trend across closed- and open-shell systems ranging from organic molecules to lanthanide complexes (\Cref{fig:dataset,fig:scaling}).

\begin{table*}[t!]
\centering
\caption{DFT SCF acceleration.
SCF wall time and cycles to convergence with the basic superposition-of-atomic-densities (SAD)~\citep{vanlenthe2006} and predicted (model) initial guesses, mean $\pm$ standard deviation over molecules.
All calculations are measured with cuEST on a single B200 GPU.
Wall time includes the construction of its initial guess, the model inference for the model guess and the SAD construction for the SAD guess.
The four molecular scale bins contain 192, 192, 196, and 72 molecules, and the last row reports results from five additional published structures outside the training scale~\citep{struthers1998,lnci16,sure2016,ni2021,spicher2020}.}
\label{tab:scf-guess}
\small
\begin{tabular}{lr r@{}l r@{}l@{\hspace{4pt}}r r@{}l r@{}l@{\hspace{4pt}}r}
\toprule
\multicolumn{2}{c}{Molecular size} & \multicolumn{5}{c}{Wall time (s)} & \multicolumn{5}{c}{SCF cycles} \\
\cmidrule(lr){1-2}\cmidrule(lr){3-7}\cmidrule(lr){8-12}
AO basis functions & Atoms (max) & \multicolumn{2}{c}{SAD} & \multicolumn{3}{c}{Model} & \multicolumn{2}{c}{SAD} & \multicolumn{3}{c}{Model} \\
\midrule
\rowcolor{black!8}\multicolumn{12}{l}{\textit{Within training scale}} \\
0--2\,K & 91 & 21.6 & {\scriptsize$\pm$42.4} & 14.0 & {\scriptsize$\pm$23.1} & ($-$35.1\%) & 23.5 & {\scriptsize$\pm$18.8} & 13.5 & {\scriptsize$\pm$8.4} & ($-$42.6\%) \\
2\,K--4\,K & 203 & 83.2 & {\scriptsize$\pm$71.6} & 63.1 & {\scriptsize$\pm$48.5} & ($-$24.2\%) & 19.4 & {\scriptsize$\pm$11.9} & 13.8 & {\scriptsize$\pm$9.7} & ($-$28.6\%) \\
4\,K--6\,K & 300 & 171.6 & {\scriptsize$\pm$99.2} & 137.7 & {\scriptsize$\pm$73.6} & ($-$19.7\%) & 15.9 & {\scriptsize$\pm$6.6} & 12.0 & {\scriptsize$\pm$5.3} & ($-$24.5\%) \\
6\,K--8\,K & 350 & 367.5 & {\scriptsize$\pm$145.0} & 288.1 & {\scriptsize$\pm$109.5} & ($-$21.6\%) & 16.5 & {\scriptsize$\pm$6.1} & 12.3 & {\scriptsize$\pm$4.6} & ($-$25.4\%) \\
All (0--8\,K) & 350 & 123.0 & {\scriptsize$\pm$134.5} & 95.9 & {\scriptsize$\pm$103.4} & ($-$22.0\%) & 19.2 & {\scriptsize$\pm$13.1} & 13.0 & {\scriptsize$\pm$7.7} & ($-$32.3\%) \\
\midrule
\rowcolor{black!8}\multicolumn{12}{l}{\textit{Outside training scale}} \\
9.0\,K--12.8\,K & 455 & 746.1 & {\scriptsize$\pm$192.2} & 576.6 & {\scriptsize$\pm$189.0} & ($-$22.7\%) & 14.8 & {\scriptsize$\pm$2.0} & 10.8 & {\scriptsize$\pm$1.6} & ($-$27.0\%) \\
\bottomrule
\end{tabular}
\end{table*}

\begin{figure*}[t!]
\centering
\includegraphics[width=\textwidth]{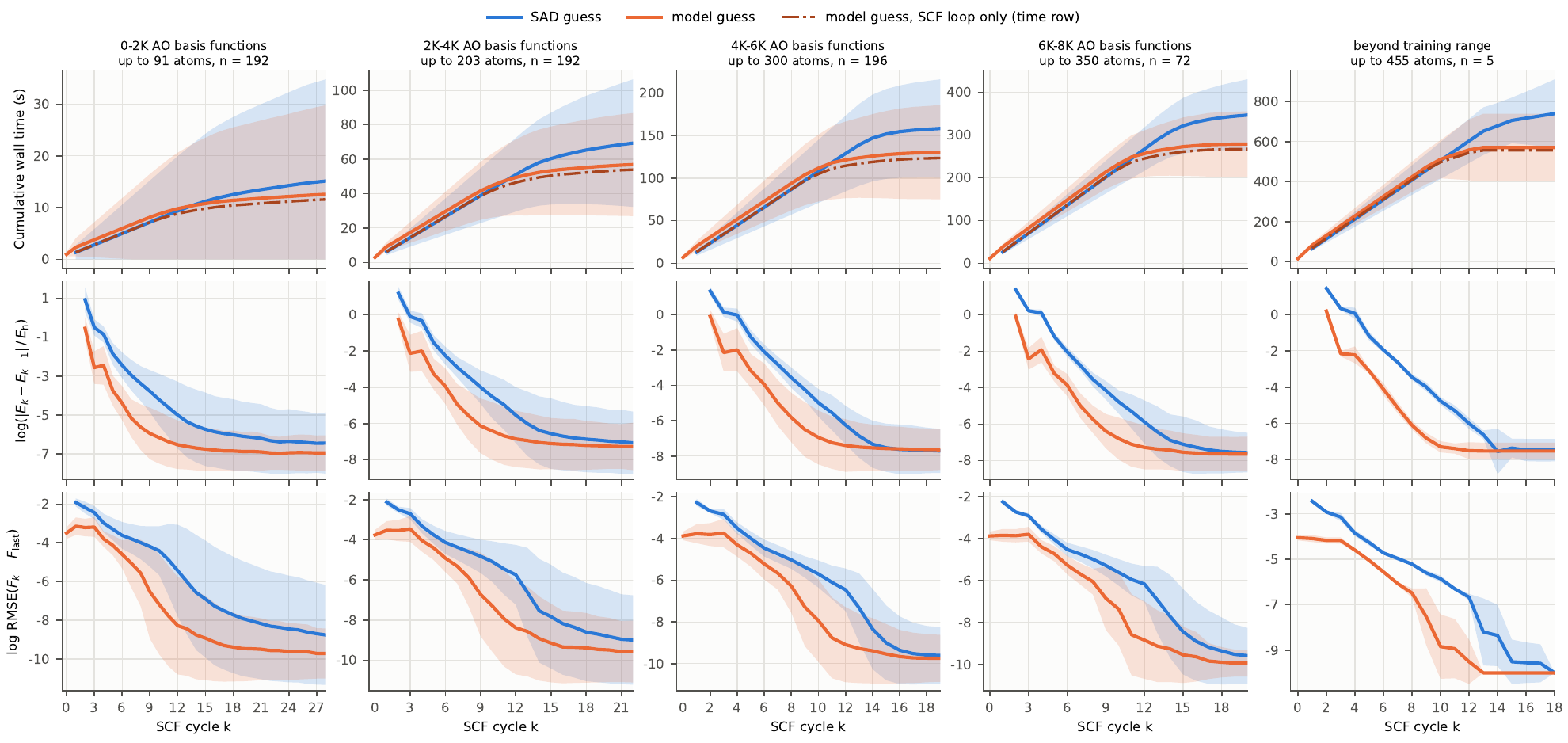}
\caption{SCF convergence with the SAD (blue) and predicted (orange) initial guesses.
We visualize the SCF convergence trajectories for the same calculations reported in \Cref{tab:scf-guess}.
Rows: cumulative wall time (initial guess and SCF; dash-dot, the predicted guess's SCF loop alone), $\log_{10}$ of the energy change, and $\log_{10}$ of the Fock-matrix RMSE to the run's converged Fock matrix, against the SCF cycle.
Each line shows the mean or the geometric mean, and the shaded region represents $\pm1$ standard deviation.}
\label{fig:scf-guess}
\Description{Blue curves show the SAD guess and orange curves the predicted guess. The three rows track elapsed time, energy change and Fock-matrix error through successive SCF cycles.}
\end{figure*}

\setlength{\intextsep}{12pt plus 2pt minus 2pt}
\setlength{\textfloatsep}{20pt plus 2pt minus 4pt}
\filbreak
\paragraph{DFT SCF cycle acceleration.}
\label{sec:exp:scf}
We investigate the Kohn--Sham DFT SCF acceleration effect of the 14.5\,B Fock-matrix model (\Cref{tab:scf-guess}).
Its predicted Fock matrix shortens the mean wall time by \SI{22.0}{\percent} for molecules within the training molecular scale.
The SCF acceleration also holds for published structures of up to 455 atoms beyond the trained molecular scale.
We run $\omega$B97M-V/def2-TZVPD SCF calculations with NVIDIA cuEST~\citep{cuest,libxc2018} on one B200 GPU.
Each calculation starts from the predicted Fock matrix or from the popular superposition-of-atomic-densities (SAD) guess~\citep{vanlenthe2006}, with SCF settings tailored to each initial guess to accelerate convergence.
We also compare both initial guesses under each set of SCF settings (Appendix \Cref{tab:scf-stabilization}).
Both methods require changes in total and one-electron energies below $10^{-6}\,E_\mathrm{h}$ and $10^{-3}\,E_\mathrm{h}$, respectively.
The wall time includes the initial guess, with the model's inference, and the SCF loop.
We report results for 652 held-out molecules of up to 350 atoms and five published structures of up to 455 atoms for which both guesses yield consistent final energies (\Cref{app:repro}).
The five structures are the mini-protein BBA5 (PDB 1T8J)~\citep{struthers1998} and four LNCI16 systems~\citep{lnci16}: two halogen-bonded capsules~\citep{sure2016}, a DNA host~\citep{ni2021}, and a boronic-ester cage~\citep{spicher2020}.
On the 652 test molecules, the mean number of SCF cycles falls from 19.2 to 13.0 (\SI{32.3}{\percent}), and the mean wall time falls from 123.0 to 95.9\,s (\SI{22.0}{\percent}).
The predicted Fock matrix reduces wall time on \SI{87.9}{\percent} of these molecules, with a median speedup of $1.25\times$.
The wall-time saving is roughly \SI{20}{\percent} to \SI{35}{\percent} in each 2,000-basis-function bin (\Cref{fig:scf-guess}) and \SI{22.7}{\percent} on the five larger structures.
To our knowledge, this is the first demonstration that a large-scale electronic-structure model with more than 10\,B parameters can reduce DFT wall time even after accounting for its inference cost.

\section{Related work}
\label{sec:related}

\paragraph{Machine-learning electronic structure models.}
Machine-learning electronic-structure models predict Hamiltonian or density matrices in orbital bases.
Molecular Hamiltonian prediction methods include PhiSNet~\citep{phisnet2021}, QHNet~\citep{qhnet2023}, and QHFlow~\citep{qhflow}.
QH9~\citep{qh9} provides a molecular benchmark, while DeepH~\citep{deeph2022,deephe3} also addresses materials.
\helm{}~\citep{helm2025} extends molecular prediction to 58 elements with an 85\,M-parameter, degree-6 eSEN backbone, and its released test archives provide our benchmark reference.
Density-matrix prediction in localized bases~\citep{densityhazra2024,densityyescas2026} also supports SCF initialization.

\paragraph{Efficient equivariant backbones.}
eSCN~\citep{escn2023} reformulates equivariant message computation using Wigner rotations and SO(2) convolutions.
EquiformerV2~\citep{equiformerv2}, eSEN~\citep{esen2025}, and UMA~\citep{uma2025} build on SO(2) convolutions.
Tensor-product libraries such as OpenEquivariance~\citep{openequivariance2025} and FlashTP~\citep{flashtp2025} accelerate tensor-product execution, whereas SPHNet~\citep{sphnet2025} learns sparse interaction combinations.
ChemP derives per-atom degree bounds $\ell_i$ from the AO basis and applies them to both node and edge updates.

\paragraph{Parallelism for graph networks.}
Distributed training methods partition model state, layer computation, or graph representations.
ZeRO~\citep{zero2020} and FSDP~\citep{fsdp2023} distribute model state, while Megatron~\citep{megatron2019} partitions computation within model layers.
Graph-parallel methods distribute node and edge embeddings and exchange node embeddings~\citep{fairchem,distequi2025,maloq2026}.
\maloqname{} evaluates several graph partitions, including atom-count balancing, edge-balancing parallelism, METIS, and recursive bisection, on molecular and materials workloads.
Unlike count-based criteria, ChemP's partition cost includes the per-atom degree bounds $\ell_i$.

\section{Conclusion}
\label{sec:conclusion}

We propose Chemistry-aware graph Parallelism (ChemP), which combines per-atom degree bounds with graph parallelism for SO(2)-based equivariant backbones.
ChemP limits computation for each atom to the highest degree required by its Fock blocks.
It then balances the resulting degree-dependent computation of chemically diverse molecules across GPUs.
For the 230.5\,M and 771\,M models, per-atom degree bounds reach the training loss of uniform degree with \SI{45}{\percent} and \SI{44}{\percent} of the training compute.
Their test RMSE stays within \SI{2.3}{\percent} of uniform degree.
ChemP reduces the training time of a 14.5\,B-parameter model by \SI{60.1}{\percent} relative to edge-balancing parallelism.
With this reduction, we train Fock-matrix models from 30.7\,M to 14.5\,B parameters on 1.07\,M molecules of up to 350 atoms spanning 83 elements.
Prediction error decreases with model size, and every model has a lower Fock-matrix MAE than the previous state of the art, \helm{}, on its two released test sets.
As an SCF initial guess, the Fock matrix predicted by the 14.5\,B model reduces DFT wall time by \SI{22.0}{\percent} on average for molecules of up to 350 atoms.
The reduction is \SI{22.7}{\percent} for molecules of up to 455 atoms beyond the training scale.
More broadly, ChemP suits SO(2)-based equivariant backbones such as eSCN and eSEN for tasks targeting high-degree properties.

\paragraph{Limitations.}
We scale model size on a fixed training set of 1.07\,M molecules.
Further data scaling remains unexplored.

\paragraph{Ethics statement.}
This study raises no ethics concerns.

\section*{Reproducibility Statement}
Additional details are provided in \Cref{app:repro}.
The graph-parallel framework and backbone kernels will be released as a standalone package.
For reproducibility, we will release the code, dataset, and model checkpoints.

\bibliography{refs_arxiv}
\bibliographystyle{ACM-Citation-Order}

\appendix
\crefalias{subsection}{appendix}
\section{Appendix}

\subsection{Angular degrees of AO output blocks}
\label{app:proof-coverage}

\begin{restatedproposition}[AO output coverage, restated]\label{thm:coverage} Let $A_i$ be the real AO space of atom $i$, a direct sum of complete integer-degree irreps, with highest degree $\ell_i^{\mathrm{AO}}$.
For $j\ne i$ set $\mathcal B_{ij}=A_i\otimes A_j^*$, and set $\mathcal B_{ii}=\mathrm{Sym}^2 A_i$ using the invariant inner product on $A_i$.
The maximum degree of an irrep in $\mathcal B_{ij}$ is $\ell_{ij}$.
Consequently the maximum over the blocks $\mathcal B_{ij}$ with $j\in\mathcal N^+(i)$ is $\ell_i$.
\end{restatedproposition}
\begin{proof} The real rotation representation $V_b$ is self-dual.
For shell degrees $a$ and $b$, Clebsch--Gordan decomposition gives
\begin{equation}
V_a\otimes V_b^*\cong\bigoplus_{q=|a-b|}^{a+b}V_q.
\end{equation}
Therefore every degree of $\mathcal B_{ij}$ is at most $\ell_{ij}$.
For $j\ne i$, a pair of highest-degree shells contains the summand $V_{\ell_{ij}}$.
Symmetry ties $\Fock_{ji}$ to $\Fock_{ij}^{\top}$ and leaves $\Fock_{ij}$ free within $\mathcal B_{ij}$.
For $i=j$, consider a highest-degree shell with $a=\ell_i^{\mathrm{AO}}$.
In its complexification, the tensor $v\otimes v$ of a highest-weight vector $v$ has weight $2a$ and is symmetric.
Its generated copy of the degree-$2a$ irrep occurs in the real symmetric square as well, since complexification of the real integer-degree representation preserves its irrep multiplicities.
Hence in both cases the upper bound is attained in the allowed block space.
Taking the maximum over $j\in\mathcal N^+(i)$ gives \Cref{eq:chem-node-cap}.
\end{proof}

\subsection{Output and embedding degrees}
\label{app:proof-hidden} The output-degree bound in \Cref{sec:method:efficient_so2} motivates two questions.
The first concerns the degrees along a construction of an equivariant target.
The second concerns the degrees available to an order-preserving readout.

Identify $V_q$ with the space $\mathcal H_q$ of real homogeneous harmonic polynomials of degree $q$ on $\mathbb R^3$.
Let $\mathcal P_q$ be the homogeneous polynomials and take $\mathcal P_q=\{0\}$ for $q<0$.
For $U\in\mathrm{SO}(3)$, the action is $(U\cdot p)(x)=p(U^\top x)$.
The harmonic decomposition~\citep[Ch.~5]{axler2001} defines the equivariant projection $\Pi_q$ by
\begin{equation}
\mathcal P_q=\mathcal H_q\oplus\|x\|^2\mathcal P_{q-2},
\qquad
\Pi_q:\mathcal P_q\longrightarrow\mathcal H_q.
\end{equation}
Write $\lambda_v(x)=v^\top x$ for the linear form associated with a vector $v$.

\begin{theorem}[Bounded-degree target construction]\label{thm:target} Fix $n$ and $\ell\ge1$.
Every polynomial $\mathrm{SO}(3)$-equivariant map $(\mathbb R^3)^n\to V_\ell$ is a finite sum of terms formed by an invariant polynomial scalar multiplying the top-degree coupling of $\ell$ vector factors.
Each vector factor is an input vector or, for at most one factor per term, the cross product of two input vectors.
The coupling can be evaluated through degrees $1,\ldots,\ell$ in order.
Such polynomial maps uniformly approximate continuous equivariant maps on each compact subset of $(\mathbb R^3)^n$.
\end{theorem}
\begin{proof} Since the kernel of $\Pi_q$ is divisible by $\|x\|^2$, for $p\in\mathcal P_q$,
\begin{equation}
\Pi_{q+1}(p\lambda_v)
 =\Pi_{q+1}\bigl(\Pi_q(p)\lambda_v\bigr).
\label{eq:harmonic-step}
\end{equation}
The map $(h,v)\mapsto\Pi_{q+1}(h\lambda_v)$ on $\mathcal H_q\times V_1$ is bilinear and equivariant.
At $e=(1,0,0)$ and $h=\Pi_q(x_1^q)$ it gives $\Pi_{q+1}(x_1^{q+1})\ne0$.
Indeed, $\|x\|^2$ is irreducible over $\mathbb R$ since its zero set contains no plane.
Unique factorization then rules out $\|x\|^2$ as a divisor of $x_1^{q+1}$.
The complexification of $V_{q+1}$ is irreducible, so its real equivariant endomorphisms are real scalars by Schur's lemma.
As $V_{q+1}$ occurs once in $V_q\otimes V_1$, the nonzero map is a scalar multiple of the top Clebsch--Gordan coupling.
Iterating \Cref{eq:harmonic-step} yields
\begingroup
\begin{align}
    \label{eq:harmonic-ladder}
T_1=\lambda_{v_1},\quad 
T_{q+1}=\Pi_{q+1}(T_q\lambda_{v_{q+1}}),\quad 
T_\ell=\Pi_\ell\!\left(\prod_{t=1}^{\ell}\lambda_{v_t}\right).
\end{align}
\endgroup

For a polynomial equivariant map $p$, set $F(u,x)=p(u)(x)$, where $u=(u_1,\ldots,u_n)$.
Then $F(Uu,Ux)=F(u,x)$ and $F$ is homogeneous of degree $\ell$ in $x$.
The first fundamental theorem for $\mathrm{SO}(3)$ expresses $F$ as a polynomial in inner products and scalar triple products of the vectors $u_1,\ldots,u_n,x$~\citep[Ch.~II]{weyl1946}.
A pair of triple products involving $x$ satisfies
\begin{equation}
\det[a\ b\ x]\,\det[c\ d\ x]
 =\det\!\left([a\ b\ x]^\top[c\ d\ x]\right).
\end{equation}
Expanding these determinants eliminates pairs of factors that are triple products involving $x$.
Keeping homogeneous degree $\ell$ in $x$ leaves a sum of terms
\begin{equation}
s(u)\,\|x\|^{2e}\prod_{t=1}^{\ell-2e}\lambda_{v_t}(x),
\end{equation}
with an invariant polynomial $s$ and at most one $v_t$ of the cross-product form.
Applying $\Pi_\ell$ to this sum fixes $p(u)$, kills the terms with $e\ge1$, and gives \Cref{eq:harmonic-ladder} for the others.

Let $f$ be continuous and equivariant, $K$ compact, and $\varepsilon>0$.
The orbit $\mathrm{SO}(3)K$ is compact.
Stone--Weierstrass gives an $\mathcal H_\ell$-valued polynomial $q$ with uniform error less than $\varepsilon$ on that orbit.
With normalized Haar measure, define
\begingroup
\begin{align}
p(u)=\int_{\mathrm{SO}(3)}U^{-1}\cdot q(Uu)\,dU,\quad \sup_{u\in K}\|p(u)-f(u)\|
 \le \sup_{v\in\mathrm{SO}(3)K}\|q(v)-f(v)\|
 <\varepsilon .
\end{align}
\endgroup The integral averages finitely many polynomial coefficients.
A change of integration variable proves equivariance, and the bound uses an invariant norm on $\mathcal H_\ell$.
\end{proof}

\begin{appendixproposition}[Degrees at readout]\label[proposition]{thm:readout} Fix atom $i$, the geometry, and the head weights.
In a fixed frame for each block $ij$, suppose the head preserves the subspace supported on $|m|\le h$ for every $h\ge0$.
Let $\mathcal X_{d_{\mathrm{in}}}$ contain all tuples of head input features with angular degrees at most $d_{\mathrm{in}}$, and let $Q_{ij}(\mathcal X_{d_{\mathrm{in}}})$ be their image under the head for block $ij$.
If that image equals $\mathcal B_{ij}$ for all $j\in\mathcal N^+(i)$, then $d_{\mathrm{in}}\ge\ell_i$.
Conversely, for $d_{\mathrm{in}}=\ell_i$, a degree-wise equivariant linear head realizes this equality if its channel map at each degree $q$ has rank equal to the multiplicity of $V_q$ in $\mathcal B_{ij}$.
\end{appendixproposition}
\begin{proof} A feature of degree at most $d_{\mathrm{in}}$ has no coefficients with $|m|>d_{\mathrm{in}}$ in any frame.
In the chosen frame, single-frame SO(2) convolution, degree-wise scalar gates and normalization, degree-wise linear maps with biases at degree zero only, masks, and sums preserve the indicated subspaces.
Their composition preserves the same subspaces.
Pick $j^\star$ for which $\ell_{ij^\star}=\ell_i$.
By \Cref{thm:coverage} the block space has a degree-$\ell_i$ summand with a vector supported on the real order pair $m=\pm\ell_i$.
For $d_{\mathrm{in}}<\ell_i$ the image of the head excludes that vector.

For sufficiency, if $\mu_q$ is the multiplicity in $\mathcal B_{ij}$, use the Clebsch--Gordan recoupling isomorphism $\Psi$ and channel maps $W_q$ to define
\begin{equation}
\Psi\circ\bigoplus_{q=0}^{\ell_i}
       (W_q\otimes I_{V_q}),
\qquad
W_q:\mathbb R^{C_q}\twoheadrightarrow\mathbb R^{\mu_q}.
\end{equation}
Every summand is onto and so is the composition.
\end{proof} The input condition in \Cref{thm:readout} includes any independent angular features supplied by geometry or label conditioning.
Depth, width, and receptive field limit which invariant scalars a finite backbone can realize.
In particular, the invariant scalars in \Cref{thm:target} can depend on atoms outside the message-passing receptive field.

\subsection{Convolution counts and composition}
\label{app:proof-g}
Order zero has $(k+1)^2$ input--output degree pairs with one dense $C\times C$ channel-block application per pair.
For each pair of nonzero orders $\pm m$ with $m>0$, the direct real form in \Cref{eq:backbone-so2} uses four such applications for each of the $(k-m+1)^2$ degree pairs.
Taking $q=k-m+1$ gives
\begingroup
\begin{align}
g(k)=(k+1)^2+4\sum_{q=1}^k q^2=\tfrac13(4k^3+9k^2+8k+3).
\end{align}
\endgroup
In particular, $g(4)=145$, $g(6)=413$, and $g(8)=897$.
The count models the order-group channel mixing.
Gating, rotations, data movement, and communication contribute separately to training time.

For a two-element graph, H has AO degree bound 1, every heavier atom has AO degree bound $\bar\ell\ge1$, and every H has a heavier neighbor.
Then H destinations have bound $\bar\ell+1$ and heavier destinations have bound $2\bar\ell$.
If $\eta$ of directed edges end at H, \Cref{eq:compute-ratio} becomes
\begin{equation}
\rho=\eta\,\frac{g(\bar\ell+1)}{g(\ell_{\max})}
 +(1-\eta)\,\frac{g(2\bar\ell)}{g(\ell_{\max})}.
\label{eq:rho-two-types}
\end{equation}
For $\bar\ell=3$ and $\eta=1/2$, the ratio is approximately $0.31$ at uniform degree bound 8 and $0.68$ at uniform degree bound 6.
At a fixed uniform degree bound, a lanthanide neighbor can raise the numerator for nearby atoms by increasing their $\ell_i$.

\subsection{Exact execution at rank-dependent degrees}
\label{app:proof-exec}

We call \Cref{eq:node-update-bound} the logical model and use execution to mean its dense, zero-padded implementation on each rank.

\paragraph{Execution degree and padding.}
Rank $r$ executes its nodes and incoming edges through $k_r=\max_{i\in\mathcal V_r}\ell_i$ on each nonempty range.
Since nodes are sorted by degree bound, $k_r$ is the degree bound of the rank's last node.
Its tensors have $(k_r+1)^2$ rows, zero above each destination's bound.
A degree-4 destination sharing a rank with a degree-8 atom uses degree-8 kernels.
With the in-degree $d_i=|\mathcal N(i)|$ of node $i$, the excess count is
\begin{equation}
\Delta_r=\sum_{i\in\mathcal V_r}d_i\,[g(k_r)-g(\ell_i)].
\label{eq:rank-padding}
\end{equation}
Consequently $\sum_r|\mathcal E_r|g(k_r)\ge\sum_i d_i g(\ell_i)$, with equality when every destination with $d_i>0$ runs at its logical bound.
The degree-adaptation ratio $\rho$ in \Cref{eq:compute-ratio} excludes this additional computation due to padding.
By reducing this padding overhead, ChemP lowers the mean total compute per batch from $6.0\times10^{15}$ to $5.7\times10^{15}$ FLOPs relative to edge-balancing parallelism with per-atom degree bounds (\Cref{tab:gp-partition})
\paragraph{Rank time estimation.}
\phantomsection
\label{app:rank-time}
We estimate rank computation time as a linear combination of measured matrix multiplication times, estimated memory traffic, and fixed operation counts at execution degree $k_r$ for $|\mathcal E_r|$ edges and $|\mathcal V_r|$ nodes.
We fit the coefficients once using a separate profiling run and reuse them throughout training.
The overhead $\Omega$ in \Cref{eq:chem-partition} is the difference between this estimate and the per-atom computation cost
$\sum_{i\in\mathcal V_r}[d_i\tau_e(\ell_i)+\tau_v(\ell_i)]$.

\paragraph{Partition-invariant execution.}
The first SO(2) convolution can populate padded degrees, and the second can feed them back into retained degrees.
The intermediate mask blocks this path before the second convolution.
The proof below establishes the equivalence and gives counterexamples for the intermediate mask and root-mean-square (RMS) statistics.
\Cref{tab:configuration-sensitivity} reports sensitivity in finite precision.

Let $X_k(C)=\bigoplus_{q=0}^k(\mathbb R^C\otimes V_q)$.
For $a\le k$, write $J_a^k$ for the zero-padding map from $X_a(C)$ to $X_k(C)$, $S_a^k$ for the restriction to $X_a(C)$, and $P_a^k=J_a^k S_a^k$.
The same symbols act on any channel width.
If a source and destination have different bounds, alignment of the source at the destination degree bound is restriction to their common degrees followed by padding to the destination degree bound.

\begin{appendixproposition}[Partition-invariant execution]\label[proposition]{prop:exec} Fix a graph, its geometry and conditioning inputs, and a partition into owned nodes and their incoming edges.
On each nonempty rank let $\max_{i\in\mathcal V_r}\ell_i\le k_r\le\ell_{\max}$.
Assume the following for every value of the common parent parameter vector $\theta$.
\begin{enumerate}
\item Initialization agrees on the logical coefficients and pads the remainder with zeros.
Every gather returns the owned node coefficients by node index, including their zero extension to the receiver's requested shape.
\item The local message uses \Cref{eq:backbone-edge-frame}.
Its rotations and radial factors agree across executions on active coefficients.
Both SO(2) operators use the corresponding rows and columns of the same parent weights.
The first also computes the active gate scalars from its original masked input using the same parent slices.
\item The same degree-wise gate function is used at every execution degree.
Each gate output reads only its own degree's embedding and corresponding scalars.
Normalization applies the logical formula, including the same stabilizer and affine parameters, to the valid degrees and writes zeros elsewhere.
For each local residual or feed-forward operation $\Phi$ at logical degree bound $a$, its executed version satisfies $\Phi_k J_a^k=J_a^k\Phi_a$, applying the padding to each tensor input as needed.
Degree-wise feed-forward maps with the same active parameters and zero output on excluded degrees satisfy this identity.
Readout and label conditioning evaluate the same logical inputs by block ID with shared weights.
\end{enumerate} In exact arithmetic and for every $\theta$, the node and edge embeddings and the decoded Fock blocks coincide with those of logical evaluation at the destination degree bounds.
Under the same scalar batch loss and normalization, the two loss functions of $\theta$ are equal and their gradients agree wherever differentiable.
For either of two changes, omitting the intermediate mask or computing RMS statistics through $k_r$, there are parameters and inputs for which retained outputs at $k_r>\ell_i$ differ from those at $k_r=\ell_i$.
\end{appendixproposition}
\begin{proof} \emph{One message.}
Fix a destination of degree bound $a=\ell_i$ and a rank of execution degree $k=k_r$.
Suppress the channel width and edge indices, and let $D_k$ be the rotation into the same edge frame in both executions.
Block diagonality in degree gives
\begingroup
\begin{align}
S_a^k J_a^k &= I,&
D_k J_a^k &= J_a^k D_a,&
D_k P_a^k &= P_a^k D_k .
\label{eq:padding-rotation}
\end{align}
\endgroup After source alignment and destination projection, the wide input is $J_a^k x$, where $x$ concatenates the two logical inputs.
The rotated input is $J_a^k w$ with $w=D_ax$.
Write the two outputs of the first convolution as $h_k(w')$ and $s_k(w')$, where $s_k(w')$ contains the additional order-zero outputs used to gate channels for input $w'$.
Let $S_{a,\mathrm g}^k$ keep the scalars for active gate channels, and write $F_{2,k}$ for the second convolution.
For any intermediate logical tensor $v$,
\begingroup
\begin{align}
S_a^k h_k(J_a^k w)&=h_a(w),\notag\\
S_{a,\mathrm g}^k s_k(J_a^k w)&=s_a(w),\notag\\
S_a^k F_{2,k}(J_a^k v)&=F_{2,a}(v).
\label{eq:padding-slices}
\end{align}
\endgroup For each retained output row, terms in padded input columns vanish, while the remaining weights, radial factors, and any scalar bias are those of the corresponding narrow map.
This proves the three equalities.
High-degree rows of $h_k(J_a^k w)$ can be nonzero.
The degree-wise gate $G_k$ and intermediate mask nevertheless give
\begingroup
\begin{align}
v &:= G_a\bigl(h_a(w),s_a(w)\bigr),\notag\\
P_a^k G_k\bigl(h_k(J_a^k w),s_k(J_a^k w)\bigr)
  &= J_a^k v .
\label{eq:padding-gate}
\end{align}
\endgroup Restricting after the second convolution and rotating back gives
\begingroup
\begin{align}
P_a^k D_k^{-1}F_{2,k}(J_a^k v)
 &= D_k^{-1}J_a^k S_a^k F_{2,k}(J_a^k v)\notag\\
 &= J_a^k D_a^{-1} F_{2,a}(v).
\label{eq:padding-message}
\end{align}
\endgroup Thus a distributed message equals the padded logical message.

\emph{Whole network.}
At initialization every embedding is the zero extension of its logical value.
Assume this at the start of a layer.
Normalization of the previous node embedding uses exactly the logical coefficients, and the first exchange retains them by node index.
\Cref{eq:padding-message} identifies each padded node message.
Summation commutes with the common padding of messages into one destination.
The local residual update preserves that padding.
The second exchange now returns the updated logical node embeddings, so the same argument applies to the edge branch.
This proves the induction.
The head and any label-conditioning terms use the same logical inputs, giving the same decoded blocks.

\emph{Backward pass.}
A padded gather is a linear map $\mathsf{AG}$ consisting of zero extension, indexing by node index, and replication.
Its Euclidean adjoint sums all contributions for a given ID and restricts to that owner's valid entries.
For example, with $J$ denoting owner-to-transport padding and $\bar z^{(r)}$ the cotangent of the same row at receiving rank $r$,
\begin{equation}
\mathsf{AG}^*(\bar z^{(0)},\ldots,\bar z^{(R-1)})
   =J^*\sum_{r=0}^{R-1}\bar z^{(r)},\qquad J^*=S .
\end{equation}
This is a sum \texttt{ReduceScatter} and a crop.
Each use of a parent parameter slice contributes its gradient to the corresponding parent entries.
Forward equality holds pointwise for all $\theta$, so the two scalar loss functions have the same derivative wherever it exists.

\emph{Counterexamples.}
Choose $a<q\le\ell_{\max}$ and one nonzero input $\alpha$ at degree and order zero.
The first SO(2) convolution may map it to degree $q$, order zero, and use the same $\alpha$ as that channel's gate scalar.
Let the second convolution return that high-degree component to degree and order zero, with all other weights zero.
Without the intermediate mask, the two executions at the same destination have retained outputs
\begin{equation}
z_{k}=\alpha\tanh(\alpha)\quad(k\ge q),
\qquad
z_{a}=0\quad(k=a).
\end{equation}
Likewise, for a single nonzero scalar $\alpha>0$ and one channel, computing the RMS over every execution degree instead of every logical degree scales the scalar to
\begin{equation}
\frac{\alpha}{\sqrt{\alpha^2/(k+1)+\varepsilon}}
\quad\text{instead of}\quad
\frac{\alpha}{\sqrt{\alpha^2/(a+1)+\varepsilon}},
\end{equation}
which differ for $a<k$ and $\varepsilon\ge0$.
In each case a linear readout of the retained scalar channel yields different outputs.
The first example can use the edge readout directly and the second can use the node readout after normalization.
\end{proof}

\subsection{Optimal contiguous partition search}
\label{app:proof-partition} Let $\widehat T(I)$ denote the value of \Cref{eq:chem-partition} on an interval $I$, and $\mathrm{Mem}(I)$ its peak-memory estimate under a range-local memory model.
Bisection with a feasibility probe is a standard bottleneck approach for contiguous partitions~\citep{bokhari1988,pinar2004}.

\begin{lemma}[Exact longest-prefix probe]\label[lemma]{lem:partition} Fix an ordered list of $n\ge1$ nodes and $1\le R\le n$ identical ranks.
Each nonempty interval $I$ has a finite cost $\widehat T(I)$ and a memory predicate that depend only on $I$.
Suppose that for nonempty $J\subseteq I$, $\widehat T(J)\le\widehat T(I)$ and memory feasibility of $I$ implies that of $J$.
For any threshold $T$, successively taking the longest feasible prefix of the remaining list covers all nodes within $R$ intervals if and only if an $R$-interval partition of time at most $T$ and feasible memory exists.
If a memory-feasible partition exists, bisection with the probe brackets the optimal bottleneck cost to any positive time tolerance.
\end{lemma}
\begin{proof} An interval is feasible when it satisfies the memory predicate and $\widehat T(I)\le T$.
Feasibility is hereditary by assumption.
Enlarging $I$ cannot decrease the execution degree or the numbers of edges and nodes.
Thus, cost monotonicity holds when the predicted rank time is nondecreasing in each of these quantities.

For a feasible $R$-interval partition let $0=b_0^\star<b_1^\star<\cdots<b_R^\star=n$ be its endpoints.
Let $b_p$ be the endpoint after the $p$th greedy step, holding it at $n$ if the list is exhausted and at its previous value if no prefix fits.
Inductively assume $b_{p-1}\ge b_{p-1}^\star$.
If $b_{p-1}\ge b_p^\star$ the induction holds at once.
Otherwise,
\begin{equation}
[b_{p-1}+1,b_p^\star]\subseteq[b_{p-1}^\star+1,b_p^\star].
\end{equation}
The left interval is feasible, so the longest prefix reaches $b_p\ge b_p^\star$.
Hence $b_R=n$.
If the probe covers all nodes with fewer than $R$ intervals, split its feasible intervals until there are $R$.
This is possible since $R\le n$, and each subinterval is feasible.

There are finitely many contiguous partitions.
If memory permits at least one, define
\begin{equation}
T^\star=\min_{\mathcal P\ \mathrm{memory\ feasible}}\,
         \max_{I\in\mathcal P}\widehat T(I).
\end{equation}
The probe succeeds exactly for $T\ge T^\star$.
An upper bracket is the maximum cost over all intervals, and a lower bound is their minimum.
Bisection tests the midpoint and keeps a feasible incumbent at the upper end.
When the bracket has width at most $\delta$, this incumbent has bottleneck cost at most $T^\star+\delta$.
If the initial upper bracket is infeasible, there is no memory-feasible $R$-interval partition.
\end{proof}

\subsection{Reproducibility details}
\label{app:repro}

\paragraph{Training.}
\Cref{tab:arms} summarizes the training configurations of the five models.
All models share the same dataset, split, and objective.
We define the token count of a batch as $|\mathcal E|+0.5\,|\mathcal V|$, assigning one token per edge and half a token per node.
The learning rate increases linearly during warm-up and remains constant thereafter.
To facilitate learning rate transfer across model sizes,
we use maximal update parametrization ($\mu$P)~\citep{mup2022}
for width scaling and scale residual updates inversely
with depth following CompleteP~\citep{dey2025completep}.
Activation checkpointing reduces peak memory by recomputing intermediate activations of $f_{\mathrm{node}}$ and $f_{\mathrm{edge}}$ during backpropagation.

\begin{table}[ht]
\caption{Model architectures and training configurations.}
\label{tab:arms}
\centering
\small
\begin{tabular}{@{}lccccc@{}}
\toprule
Model & 30.7\,M & 230.5\,M & 771\,M & 3.56\,B & 14.5\,B \\
\midrule
Width $C$ & 64 & 128 & 192 & 320 & 512 \\
Layers $L$ & 2 & 4 & 6 & 10 & 16 \\
Activation-checkpointed layers & 0 & 0 & 0 & 0 & 10 \\
\midrule
Maximum degree $\ell_{\max}$ & \multicolumn{5}{c}{8} \\
Training epochs for Fock benchmarks & \multicolumn{5}{c}{10} \\
Micro-batch budget (tokens) & \multicolumn{5}{c}{80\,K} \\
Global batch budget (tokens) & \multicolumn{5}{c}{640\,K} \\
Base learning rate & \multicolumn{5}{c}{$4\times10^{-4}$} \\
Warm-up steps & \multicolumn{5}{c}{1\,K} \\
Width scaling & \multicolumn{5}{c}{$\mu$P ($C_0=128$)} \\
Depth scaling & \multicolumn{5}{c}{Residual multiplier $3/L$} \\
EMA decay & \multicolumn{5}{c}{0.999} \\
Autocast precision & \multicolumn{5}{c}{bf16} \\
Message aggregation precision & \multicolumn{5}{c}{fp32} \\
\bottomrule
\end{tabular}
\end{table}
\paragraph{Parallelism comparison.}
The \maloqname{} baseline is \maloqname{}'s edge-balancing parallelism with uniform degree, implemented in our training framework.
Each batch of \Cref{tab:gp-effect} is one micro-batch of training molecules with the training size, $|\mathcal E|+0.5\,|\mathcal V|\le\num{80000}$.
When training the 14.5\,B model, ChemP allows us to retain activations in the last six layers to avoid recomputation.
Since the \maloqname{} baseline runs out of memory on some batches under this setting, we checkpoint all 16 layers for all methods in the comparison.
The peak memory estimate in \Cref{sec:background:gp} uses a memory model fitted to B200 measurements, assuming uniform degree 8, eight-way FSDP, and activation checkpointing across all 16 layers without graph parallelism.

At most \SI{30}{\percent} of the edges of a batch have angular-degree bounds 7--8, compared with \SI{1.2}{\percent} over the training set.
The twelve chemical domains group the source domains of \Cref{fig:dataset}.
Organic molecules, organic reactivity, proteins, nucleic acids, and electrolytes follow the dataset categories.
Transition-metal and lanthanide domains are drawn from the metal-complex and electrolyte categories, and non-covalent clusters from the electrolyte and other categories.
Compute is the FLOPs of one batch summed over ranks, counted by a FLOP model on the executed partitions.
The FLOP model includes the matrix multiplications and the element-wise, normalization, and aggregation operations of the forward pass, recomputation, and backward pass.
The time per batch is measured with CUDA events from the start of the batch to the end of the backward pass and maximized over the eight ranks.
We measure each batch three times in each of three independent runs and report the median of the three run-level medians.
\Cref{tab:gp-constructed} reports nine constructed batches that vary the share of high-degree edges or are dominated by one molecule.

\begin{table}[ht]
\caption{Training cost per batch for ChemP and \maloqname{} on constructed batches with the 14.5\,B model as in \Cref{tab:gp-effect}, one batch per row.
Mixed-degree batches vary the share of edges with bound 7 or 8.
The other batches vary how strongly one molecule dominates.
Parentheses give the change of ChemP relative to \maloqname{}.}
\label{tab:gp-constructed}
\centering
\small
\setlength{\tabcolsep}{4pt}
\begin{tabular}{@{}rrrrrr@{}}
\toprule
 & Edges at & \multicolumn{2}{c}{Compute ($10^{15}$ FLOPs, $\downarrow$)} & \multicolumn{2}{c}{Time per batch (s, $\downarrow$)} \\
\cmidrule(lr){3-4}\cmidrule(lr){5-6}
Molecules & degree 7--8 (\%) & \maloqname{} & ChemP & \maloqname{} & ChemP \\
\midrule
\multicolumn{6}{@{}l}{\emph{Mixed degrees}} \\
31 & 0.0 & 16.2 & 5.7 ($-$65.0\%) & 3.04 & 1.15 ($-$62.3\%) \\
26 & 5.0 & 16.1 & 6.1 ($-$62.4\%) & 3.11 & 1.27 ($-$59.0\%) \\
32 & 9.7 & 16.1 & 6.7 ($-$58.7\%) & 3.10 & 1.33 ($-$57.1\%) \\
32 & 19.6 & 16.2 & 7.0 ($-$56.4\%) & 3.15 & 1.44 ($-$54.2\%) \\
41 & 27.0 & 16.1 & 7.3 ($-$54.5\%) & 3.12 & 1.42 ($-$54.5\%) \\
\midrule
\multicolumn{6}{@{}l}{\emph{One dominant molecule}} \\
1 & 0.0 & 16.3 & 4.9 ($-$69.6\%) & 3.05 & 1.04 ($-$66.0\%) \\
2 & 0.0 & 16.3 & 5.7 ($-$65.2\%) & 3.06 & 1.14 ($-$62.9\%) \\
16 & 0.0 & 16.2 & 5.6 ($-$65.1\%) & 3.06 & 1.15 ($-$62.5\%) \\
42 & 25.4 & 16.1 & 7.3 ($-$55.0\%) & 3.15 & 1.43 ($-$54.6\%) \\
\bottomrule
\end{tabular}
\end{table}

\paragraph{Ablation of the partitioning cost model.}
Without the profiling used in \Cref{eq:chem-partition}, we can instead balance the theoretical SO(2) computation across ranks.
To estimate each atom's theoretical SO(2) computation, we multiply its number of incoming edges $d_i$ by the per-edge computation $g(\ell_i)$ (\Cref{eq:num_so2}).
We replace the fitted rank time $\widehat T_r(\mathcal P)$ in the partitioning objective with $\sum_{i\in\mathcal V_r}d_i g(\ell_i)$, keeping the partitioning algorithm and memory constraint unchanged.
This estimate overlooks the additional computation due to padding (\Cref{eq:rank-padding}).
Using the fitted rank time reduces compute imbalance from 1.58 to 1.03 and mean time per batch from \SI{1.74}{s} to \SI{1.18}{s} (\Cref{tab:partition-cost}).

\begin{table*}[!ht]
\caption{Ablation of the partitioning cost model for the 14.5\,B model on eight B200 GPUs, averaged over the same 48 batches as in \Cref{tab:gp-partition}.
Both configurations use per-atom degree bounds.}
\label{tab:partition-cost}
\centering
\scriptsize
\setlength{\tabcolsep}{2.5pt}
\begin{tabular}{@{}lrrr@{}}
\toprule
Partitioning cost
 & Total compute ($10^{15}$ FLOPs, $\downarrow$)
 & \shortstack{Compute imbalance ($\downarrow$)\\slowest rank / mean rank}
 & Time per batch (s, $\downarrow$) \\
\midrule
Theoretical SO(2) computation & 6.2 & 1.58 & 1.74 \\
Fitted rank time (ChemP) & 5.7 & 1.03 & 1.18 \\
\bottomrule
\end{tabular}
\end{table*}

\paragraph{Scaling.}
Fewer than eight GPUs cannot hold the optimizer and FSDP state of the training configuration.
The scaling experiments therefore time the forward pass, training loss, and backward pass of one batch with weights replicated on every GPU, all 16 layers recomputed, and no memory constraint on the partition.
Strong scaling uses four batches of size $|\mathcal E|+0.5\,|\mathcal V|\le\num{40000}$ with a maximum degree of 6.
For each of two independent runs, we take the maximum time across ranks in each repeat and sum the four batch medians, each over five repeats.

\paragraph{Prediction sensitivity.}
The all-domain batch contains 19 training molecules sampled over all domains, with a maximum degree of 6.
Outputs are evaluated without gradients, with fixed random weights, flow noise, and time, and the norms run over all predicted coefficients of the batch.
One GPU means execution without graph parallelism, and runs on fewer than eight GPUs have no memory constraint on the partition.
Repeated evaluations rerun an unchanged configuration in a new process and with random frames.
Gradients are compared on a three-molecule batch, small enough that its full parameter gradient fits on one GPU.

\paragraph{DFT calculations.}
For both initial guesses, we use NVIDIA cuEST 0.3.0 with the same $\omega$B97M-V/def2-TZVPD settings and def2 effective core potentials for $Z>36$.
We use density fitting with def2-universal-jkfit for Coulomb interactions and seminumerical Grid-K for exact exchange.
The grid levels for exact exchange, semilocal exchange-correlation, and self-consistent VV10 are 2, 4, and 1, respectively.
The integral screening and linear dependence thresholds are $10^{-12}$ and $10^{-7}$, respectively.

\paragraph{SCF evaluation.}
For the SCF evaluation, we train the 14.5\,B model in \Cref{tab:helm-hamiltonian} for 11 additional epochs to allow further convergence.
We use the exponential moving average weights from epoch 21 and three flow steps.
Both methods use direct inversion in the iterative subspace (DIIS)~\citep{diis1980} for up to 100 SCF cycles.
We tailor the SCF settings to each initial guess to accelerate convergence while keeping the convergence criteria identical.
For SAD, we use Fock damping of 0.7 and a level shift of $0.25\,E_\mathrm{h}$ to stabilize early iterations.
For the model guess, we omit both and retain only overlap eigenvectors with eigenvalues above 0.03 during initial diagonalization.
Of 712 held-out molecules, SAD and the model guess converge on 687 (\SI{96.5}{\percent}) and 684 (\SI{96.1}{\percent}), respectively.
Convergence fails with SAD alone on 12 molecules, with the model guess alone on 15, and with both on 13.
Of these 40 molecules, 22 are open-shell systems and 21 contain lanthanides.

For the 672 molecules where both methods converge, the median absolute difference in final total energy is $3.35\times10^{-8}\,E_\mathrm{h}$.
We report timings for the 652 molecules whose final energies agree within $3\times10^{-4}\,E_\mathrm{h}$.
Among the remaining 20 molecules, the model guess yields a lower final energy in 13 cases and a mean final energy $7.57\,\mathrm{m}E_\mathrm{h}$ (\SI{0.00021}{\percent}) lower than that obtained with SAD across all 20 molecules.
All five larger structures also satisfy the convergence and energy agreement criteria.

The \SI{22.0}{\percent} reduction in mean wall time has a 95\% confidence interval of \SIrange{20.1}{23.9}{\percent}, estimated by paired bootstrap resampling of the 652 molecules with 2,000 replicates.

\paragraph{SCF initialization ablation.}
The SCF settings that help convergence from one initial guess may slow convergence from another.
Damping and level shifting help stabilize early SCF iterations from SAD but may unnecessarily slow the refinement of a predicted Fock matrix that already approximates the converged solution.
Instead, the model guess may benefit from rapid early SCF updates to correct errors in the initial electron density that Fock-matrix RMSE training does not directly penalize.
We therefore omit both for the model guess.
Small overlap eigenvalues can amplify Fock prediction errors during orthogonalization.
We therefore filter out the corresponding directions during initial diagonalization using a fixed threshold of 0.03.
This threshold is a hyperparameter set in advance and requires no reference Fock matrix for the molecule being evaluated.
To assess how these settings affect convergence, we evaluate both initial guesses under each set of SCF settings used in \Cref{tab:scf-guess} (\Cref{tab:scf-stabilization}).
With the settings chosen for SAD, the model guess requires more SCF cycles than SAD (41.1 vs.~18.2).
Conversely, with the settings chosen for the model, the model guess requires fewer SCF cycles (12.5 vs.~18.1) and achieves a higher convergence rate (\SI{96.7}{\percent} vs.~\SI{89.2}{\percent}).
These results highlight the importance of tailoring SCF settings to each initial guess.
We leave the development of training objectives that better align Fock-matrix prediction with SCF initialization to future work.

\begin{table*}[!ht]

\caption{Comparison of SAD and the 14.5\,B model under two sets of SCF settings on one B200 GPU.
The top group uses the guess-specific SCF settings of \Cref{tab:scf-guess}.
The middle and bottom groups apply the settings chosen for SAD and the model, respectively, to both initial guesses.
Stabilization combines Fock damping of 0.7 and a level shift of $0.25\,E_\mathrm{h}$.
Filtering retains only overlap eigenvectors with eigenvalues above 0.03 during initialization.
Convergence rates use all 426 molecules with fewer than \num{4000} AO basis functions.
Wall time and SCF cycles are means $\pm$ standard deviations over the same 336 molecules that converge under all four configurations with a final energy spread of at most $3\times10^{-4}\,E_\mathrm{h}$.
Wall time includes initial-guess construction and, for the model, inference.
Bold marks the best value in each column within each group.}
\label{tab:scf-stabilization}
\centering
\small
\begin{tabular}{@{}lccrrr@{}}
\toprule
Initial guess & Stabilization & Filtering & Converged, $n$ (\%) & Wall time (s) & SCF cycles \\
\midrule
\multicolumn{6}{@{}l}{\emph{Guess-specific SCF settings used in \Cref{tab:scf-guess}}} \\
SAD & On & Off & 406 (95.3) & 45.9{\scriptsize$\,\pm$53.1} & 18.2{\scriptsize$\,\pm$10.5} \\
Model & Off & On & \textbf{412 (96.7)} & \textbf{35.7}{\scriptsize$\,\pm$38.0} & \textbf{12.5}{\scriptsize$\,\pm$6.5} \\
\midrule
\multicolumn{6}{@{}l}{\emph{SCF settings used for SAD in \Cref{tab:scf-guess}}} \\
SAD & On & Off & \textbf{406 (95.3)} & \textbf{45.9}{\scriptsize$\,\pm$53.1} & \textbf{18.2}{\scriptsize$\,\pm$10.5} \\
Model & On & Off & 396 (93.0) & 114.8{\scriptsize$\,\pm$122.5} & 41.1{\scriptsize$\,\pm$13.0} \\
\midrule
\multicolumn{6}{@{}l}{\emph{SCF settings used for the model in \Cref{tab:scf-guess}}} \\
SAD & Off & On & 380 (89.2) & 46.4{\scriptsize$\,\pm$52.5} & 18.1{\scriptsize$\,\pm$9.2} \\
Model & Off & On & \textbf{412 (96.7)} & \textbf{35.7}{\scriptsize$\,\pm$38.0} & \textbf{12.5}{\scriptsize$\,\pm$6.5} \\
\bottomrule
\end{tabular}
\end{table*}

\subsection{Dataset and split details}
\label{app:data}

Closed-shell molecules are selected with validated charge and spin metadata.
Where orbital data are available, which excludes the \helm{} data, the molecules must also have only doubly occupied or unoccupied orbitals, one orbital-energy spectrum, and one Fock matrix.
The test split contains 40\,K internal test molecules and 5.8\,K molecules from the released \helm{} benchmarks CSH\_all\_5k and CSH\_common\_1k.
Among the internal test molecules, CSH\_organic\_2.5k contains the 2,519 closed-shell molecules with our ORCA labels on OMol25 geometries, and CSH\_58k the 1,678 molecules from the OMol\_CSH data of \helm{}.
To avoid overlap with the released \helm{} benchmarks, we exclude 273 training molecules and five validation molecules whose formulas occur in the \helm{} test sets.

\begin{figure*}[t]
\centering
\includegraphics[width=\linewidth]{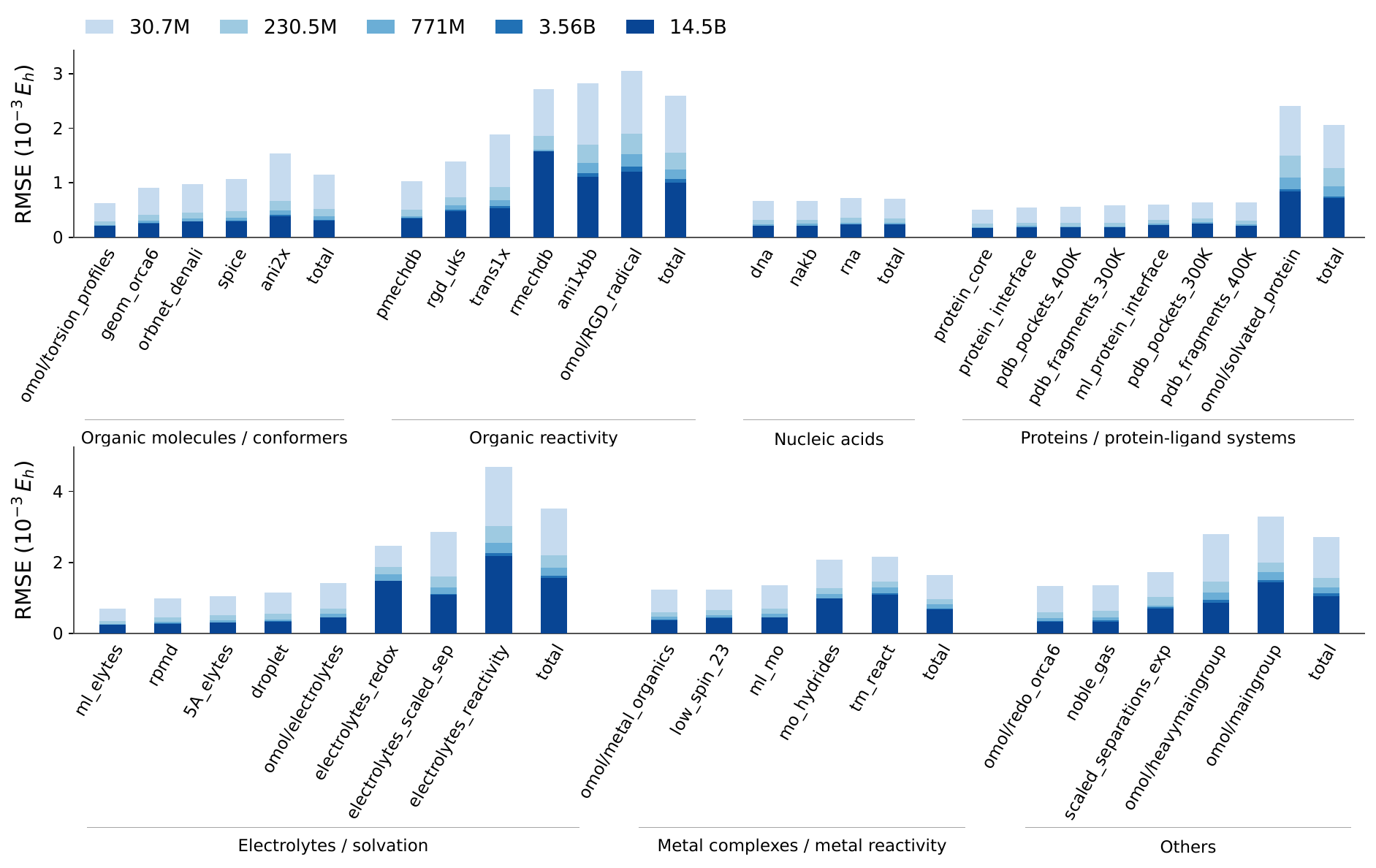}
\caption{Validation AO RMSE ($10^{-3}E_h$, molecule mean) of the 40 source domains across model sizes after 10 epochs.
Category totals pool their domains.}
\label{fig:benchmark-domains-full}
\Description{The plots compare validation errors after 10 epochs for models of different sizes in each of 40 source domains, with pooled results for each chemical category.}
\end{figure*}

\subsection{Training details}
\label{app:training}

\paragraph{Targets and objective.}

Let $x_1$ be the standardized irrep target.
The endpoint-predicting flow model is trained on $x_t=(1-t)x_0+t\,x_1$, where $t\in[0,1]$ and $x_0$ has independent zero-mean Gaussian components.
Conditioned on $\mathbf M$, $t$, and $x_t$, the model predicts the endpoint $\hat x_1$.
The RMSE loss is evaluated after undoing standardization, in physical units.
At inference, we integrate with three Euler steps and evaluate the backbone, which receives the time embedding, at each step.

\paragraph{Label encoder.}
To condition endpoint predictions on the noisy target, the label encoder maps $x_t$ into the backbone embedding space separately at each degree $\ell$.
Each degree uses two linear layers, with SiLU between the two layers only at $\ell=0$ and no biases at $\ell>0$ to preserve equivariance.
The output linear layer is zero-initialized, so the encoder output is zero at initialization.
Separate node and edge encoders produce tensors with $(\ell_{\max}+1)^2$ angular coefficients and $C$ channels per node or edge, which are added to the corresponding backbone embeddings before the prediction head.

\paragraph{Target standardization.}
We apply an $\ell$-wise scale and shift to on-site targets for numerical stability while preserving equivariance.
At $\ell=0$ we subtract a mean and divide by a standard deviation, both per element and per column.
At $\ell>0$, the mean must be zero and the scale must be a single scalar per irrep instance.
Off-site targets remain in their original units because their variance depends on interatomic distance.

\paragraph{Benchmark evaluation.}
The Fock benchmarks in \Cref{tab:helm-hamiltonian} use the same test molecules across model sizes: 1,008 and 4,813 for CSH\_common\_1k and CSH\_all\_5k, and 2,519 and 1,678 for CSH\_organic\_2.5k and CSH\_58k, respectively.
All Fock models are evaluated at epoch 10 for \Cref{tab:helm-hamiltonian}.

\subsection{Equivariant backbone details}
\label{app:backbone}

\paragraph{Order truncation in EquiformerV2.}
EquiformerV2 keeps only the orders $|m|\le m_{\max}$ of its SO(2) convolutions and chooses $m_{\max}$ per dataset~\citep{equiformerv2}.
\Cref{tab:equiformerv2-orders} lists the settings of its hyper-parameter tables: $m_{\max}$ is 2 or 3 at $\ell_{\max}=6$ on OC20 and OC22, while on QM9 all orders are kept.

\begin{table}[ht]
\caption{Maximum degree $\ell_{\max}$ and maximum order $m_{\max}$ of EquiformerV2 per dataset, from the hyper-parameter tables (Tables 7, 9, 11, and 13) of \citet{equiformerv2}.}
\label{tab:equiformerv2-orders}
\centering
\small
\begin{tabular}{lrr}
\toprule
Dataset and setting & $\ell_{\max}$ & $m_{\max}$ \\
\midrule
OC20 S2EF-2M, base setting & 6 & 2 \\
OC20 S2EF-All+MD, smaller model & 4 & 2 \\
OC20 S2EF-All and S2EF-All+MD, main model & 6 & 3 \\
OC20 IS2RE & 6 & 2 \\
OC22 & 6 & 2 \\
QM9 & 4 & 4 \\
\bottomrule
\end{tabular}
\end{table}

\paragraph{Angular coefficients and initialization.}
Each degree $\ell$ of an embedding has $2\ell+1$ coefficients per channel, indexed by order $m=-\ell,\ldots,\ell$.
The $2\ell+1$ coefficients transform under the Wigner rotation matrix $\mathbf D^{(\ell)}$, for both node and edge embeddings.

Initialization encodes molecular attributes in node embeddings and scalar edge attributes.
Element, charge, and spin-multiplicity embeddings initialize the $\ell=0$ node coefficients, which also receive the flow-time embedding.
Scalar edge attributes $\phi_{ij}$ concatenate source and destination element embeddings with a Gaussian expansion of $\|\mathbf r_j-\mathbf r_i\|$.

\textbf{SO(2) message computation.}
For an edge $j\to i$ on rank $r$, write $a=\ell_i$ and $k=k_r$, the execution degree of \Cref{app:proof-exec}.
Align both endpoint tensors to shape $(k+1)^2\times C$ by restriction or zero extension.
Write $x_k$ for their channel concatenation and $P_a^k$ for the mask that sets all degrees above $a$ to zero.
With $\mathbf U_{ij}$ a rotation aligning the edge with the convolution axis, the rotated input is
\begin{equation}
D_{ij,k}=\bigoplus_{\ell=0}^k\mathbf D^{(\ell)}(\mathbf U_{ij}),
\qquad
\widetilde{\mathbf z}_{ij}=D_{ij,k}P_a^k x_k .
\label{eq:backbone-message}
\end{equation}
The scalar edge attributes $\phi_{ij}$ determine radial scales in the first convolution $F_{1,k}$.
From the same input, it computes the embedding $h_k$ and a separate group $s_k$ of order-zero scalars with rows assigned to the gated channels.
The eSEN-style gate $G_k$ applies SiLU to the degree-zero embeddings and multiplies each higher-degree channel by the tanh of its gate scalar, shared across all its orders.
The second convolution $F_{2,k}$ maps the gated tensor to $C$ channels.
The full message is
\begingroup
\begin{align}
(h_k,s_k)&=F_{1,k}(\widetilde{\mathbf z}_{ij};\phi_{ij}),\notag\\
f_{\mathrm{msg},k}(x_k;\ell_i)
 &=P_a^k D_{ij,k}^{-1}F_{2,k}\!\left(P_a^k G_k(h_k,s_k)\right).
\label{eq:backbone-edge-frame}
\end{align}
\endgroup The mask preceding $F_{2,k}$ removes excluded degrees before they can contribute to a retained output.
The final mask restores the zero-padded embedding.
Both rotations act on the complete rank shape and leave the degree blocks separate.

In the real convention of eSCN~\citep{escn2023}, each pair of orders $(m,-m)$ is processed by a block of learned channel maps $y_{\ell_{\mathrm{out}},\pm m,\ell_{\mathrm{in}}}$.
For $1\le m\le\ell_{\mathrm{out}}\le k$,
\begin{equation}
\begin{pmatrix}
(z')^{(\ell_{\mathrm{out}})}_m\\
(z')^{(\ell_{\mathrm{out}})}_{-m}
\end{pmatrix}
=\sum_{\ell_{\mathrm{in}}=m}^{k}
\begin{pmatrix}
y_{\ell_{\mathrm{out}},m,\ell_{\mathrm{in}}}&-y_{\ell_{\mathrm{out}},-m,\ell_{\mathrm{in}}}\\
y_{\ell_{\mathrm{out}},-m,\ell_{\mathrm{in}}}&y_{\ell_{\mathrm{out}},m,\ell_{\mathrm{in}}}
\end{pmatrix}
\begin{pmatrix}
\widetilde z^{(\ell_{\mathrm{in}})}_m\\
\widetilde z^{(\ell_{\mathrm{in}})}_{-m}
\end{pmatrix}.
\label{eq:backbone-so2}
\end{equation}
At $m=0$ there is one real channel map per input--output degree pair.
The expression omits scalar biases and the additional first-convolution gate rows.
All active rows and columns are slices of shared parent parameters.

\paragraph{Residual updates.}
Node and edge branches share the message structure but differ in aggregation and normalization.
For the node branch, each rank applies RMS normalization $f_{\mathrm{norm},1}^{n}$ to its own nodes before the exchange.
In \Cref{eq:node-update-bound}, the source embedding is normalized at $\ell_j$ before restriction to $\ell_i$.
The second normalization $f_{\mathrm{norm},2}^{n}$ precedes the feed-forward network (FFN) $f_{\mathrm{FFN}}^{n}$.
The edge branch uses separate modules $f_{\mathrm{norm},1}^{e}$, $f_{\mathrm{norm},2}^{e}$, and $f_{\mathrm{FFN}}^{e}$.
For the node and edge messages in \Cref{eq:node-update-bound}, let
$\mathbf a_{ij}^{(s)}=f_{\mathrm{msg}}^n(\mathbf z_{j,\le\ell_i}^{(s-1)},\mathbf z_i^{(s-1)})$
and
$\mathbf b_{ij}^{(s)}=f_{\mathrm{msg}}^e(\mathbf z_{j,\le\ell_i}^{(s)},\mathbf z_i^{(s)})$.
The residual updates are
\begingroup
\begin{align}
f_{\mathrm{res}}^n\Big(\textstyle\sum_{j\in\mathcal N(i)}\mathbf a_{ij}^{(s)},\,\mathbf z_{i}^{(s-1)}\Big)
 &=\mathbf u_i^n+f_{\mathrm{FFN}}^n\big(f_{\mathrm{norm},2}^n(\mathbf u_i^n)\big),
 &\mathbf u_i^n&=\mathbf z_i^{(s-1)}+\textstyle\sum_{j\in\mathcal N(i)}\mathbf a_{ij}^{(s)},
\label{eq:backbone-node-update}\\
f_{\mathrm{res}}^e\big(\mathbf b_{ij}^{(s)},\,\mathbf z_{ij}^{(s-1)}\big)
 &=\mathbf u_{ij}^e+f_{\mathrm{FFN}}^e\big(f_{\mathrm{norm},2}^e(\mathbf u_{ij}^e)\big),
 &\mathbf u_{ij}^e&=\mathbf z_{ij}^{(s-1)}+f_{\mathrm{norm},1}^e\big(\mathbf b_{ij}^{(s)}\big),
\label{eq:backbone-edge-update}
\end{align}
\endgroup
where the residual multiplier $3/L$ in \Cref{tab:arms} is omitted for clarity.

Messages masked at the destination bound occupy the rank's $(k_r+1)^2$ angular rows and are summed in fp32 before the residual addition.
The feed-forward modules act degree-wise.

\paragraph{Normalization and tensor sizes.}
Each normalization computes its statistics over degrees $\ell\le\ell_i$ (nodes, and edges into node $i$) and writes zeros above the bound.
The backbone's equivariant RMS normalization weights the squared coefficients of degree $\ell\le\ell_{\max}$ by $1/[(2\ell+1)(\ell_{\max}+1)]$, so that every degree contributes equally regardless of its $2\ell+1$ orders.
We replace $\ell_{\max}$ by the node's bound $\ell_i$.
The affine parameters are sliced from the parent module, preserving gradient flow to those parameters.
The final normalization also operates at the bound.
Rows are zero-padded to $(\ell_{\max}+1)^2$ only for label conditioning and the prediction head, which computes each row up to its bound.

A rank with no incoming edges skips message computation and uses a zero aggregated message for its node updates.

\end{document}